\documentclass[10pt,twocolumn,letterpaper]{article}

\usepackage[pagenumbers]{cvpr} 

\usepackage{multirow}
\usepackage{tabularx}
\usepackage{multirow}
\usepackage[table]{xcolor}

\usepackage{tabularx}
\usepackage[table]{xcolor}

\usepackage{makecell}
\usepackage{bbold}
\usepackage{mathtools}

\usepackage{algpseudocode}
\usepackage{algorithm}

\definecolor{cvprblue}{rgb}{0.21,0.49,0.74}
\usepackage[pagebackref,breaklinks,colorlinks,allcolors=cvprblue]{hyperref}

\definecolor{cluster0}{HTML}{1F77B4} 
\definecolor{cluster1}{HTML}{FF7F0E} 
\definecolor{cluster2}{HTML}{2CA02C} 
\definecolor{cluster3}{HTML}{D62728} 

\def\confName{CVPR}
\def\confYear{2027}

\title{\ours: Aligning VLMs through Audio-Guided Test-Time Personalization for Fine-Grained Emotion Recognition}

\author{
Muhammad Osama Zeeshan$^{1}$ \quad
Masoumeh Sharafi$^{1}$ \quad
Alessandro Lameiras Koerich$^{2}$ \\
François Brémond$^{3}$ \quad
Marco Pedersoli$^{1}$ \quad
Eric Granger$^{1}$ \\[4pt]
$^{1}$LIVIA, ILLS, Dept. of Systems Engineering, ETS Montreal, Canada \\
$^{2}$LIVIA, Dept. of Software and IT Engineering, ETS Montreal, Canada \\
$^{3}$Inria, Université Côte d'Azur, Sophia Antipolis, France
}

\newcommand\ours{{\textsc{Align-Tailor}}}
\newcommand\oursft{{\textsc{Align-Tailor-FT}}}
\newcommand\ourstt{{\textsc{Align-Tailor-TTA}}}
\newcommand\war{\texttt{WAR}}
\newcommand\fonescore{\texttt{F1}}

\newcommand\oursdsp{\texttt{SPD}}

\newcommand\stressid{\texttt{StressID}}
\newcommand\bah{\texttt{BAH}}

\begin{document}
\maketitle
\begin{abstract}
Video-based emotion recognition (ER) is inherently multimodal, as subtle affective states are expressed through subject-specific combinations of facial, vocal, and language cues. Test-time adaptation (TTA) methods have been successfully employed to personalize vision--language models (VLMs) during inference for facial ER. However, state-of-the-art VLMs mainly rely on visual--textual alignment and often overlook complementary information from other modalities. 
To address this limitation, we propose \oursft, an efficient multimodal approach that augments visual semantics based on action units (AUs) with an acoustic cluster dictionary. Audio is incorporated as an additional modality, providing complementary acoustic cues for ER. Specifically, source-domain acoustic representations are clustered into an audio dictionary, and a Similarity-to-Probability Dictionary (\oursdsp) module maps cluster similarities directly to class probabilities without requiring a trainable audio classifier. These probabilities are fused with AU-guided visual predictions during source pretraining. 
A generic model is often insufficient for target subjects because expressive behavior and modality reliability vary across individuals. To address this, we introduce \ourstt, a test-time personalization method that selects the visual window whose prediction is both confident and consistent with the audio probabilities. The synchronized audio segment is then employed with the selected visual window to adapt AU prompts and a lightweight subject-specific correction parameter. 
Experiments on \stressid~and \bah~datasets show that \ours~achieves state-of-the-art performance CLIP-based and TTA methods for ER. Results further show stronger subject-wise personalization across target subjects. Our code: \href{https://github.com/osamazeeshan/Align-TAILOR}{https://github.com/osamazeeshan/Align-TAILOR}.
\end{abstract}

\section{Introduction}
\label{sec:intro}

Understanding human emotions in video is a fundamental problem in affective computing, with applications in human--computer interaction, mental health assessment, and behavioral understanding~\cite{aslam2023privileged,zeeshan2024subject,sharafi2025disentangled, zeeshan2025progressive, praveen2026weakly}.
Video-based ER is inherently multimodal~\cite{praveen2022joint,zeeshan2026musaco,aslam2024distilling,tzirakis2017end}, as subtle emotional states are rarely expressed through a single cue. Instead, they typically emerge from complementary facial, vocal, and language patterns that vary across individuals and contexts. 
Furthermore, recognizing subtle and fine-grained emotions remains challenging because these cues are often low-intensity, ambiguous, and highly subject-dependent. Different individuals may express the same emotional state through different facial and acoustic patterns, making test-time personalization important for maintaining performance on unseen, unlabeled target subjects.

Recent VLMs such as CLIP have shown strong capabilities in learning aligned visual and textual representations, enabling flexible semantic reasoning and transfer to downstream ER tasks~\cite{wu2023bidirectional,li2022blip,yan2023unloc}. However, most VLM-based ER methods remain limited to visual--textual alignment and can overlook complementary acoustic evidence. 
Several studies have incorporated AUs~\cite{martinez2017automatic} into ER  models~\cite{belharbi2024guided,li2023compound,liu2023facial}. AUs provide structured and interpretable descriptions of localized facial muscle activations. More recently,~\citet{zeeshan2026clip} introduced AU descriptions as structured textual prompts within CLIP, enabling fine-grained visual--semantic alignment and subject-specific prompt adaptation without requiring AU annotations or descriptions generated by large language models (LLMs). Nevertheless, existing AU-guided and TTA-based VLM methods remain restricted to the visual modality, limiting their ability to exploit acoustic cues when facial expressions are weak, ambiguous, or subject-dependent. Motivated by this, we introduce audio as an additional modality to capture vocal patterns that provide meaningful acoustic cues and complement AU-based visual semantics for fine-grained ER.

In this paper, we introduce a modality-specific acoustic alignment dictionary to combine audio cues with AU-guided visual--textual representations for fine-grained multimodal ER. AUs provide a structured semantic description of facial muscle activation patterns for the visual modality~\cite{martinez2017automatic}. Similarly, our goal is to capture recurring acoustic patterns from the audio signal that are informative for understanding a human emotional state and use them as guidance for more reliable fine-grained ER. To this end, we propose \oursft, a multimodal source-pretraining approach that combines the AU-based visual branch with a modality-specific audio dictionary. Instead of training a large audio encoder or introducing an additional audio classifier, source-domain acoustic representations are extracted from a well-defined OpenSMILE~\cite{eyben2010opensmile, eyben2016geneva} feature extractor and clustered to construct an acoustic-cluster dictionary, where each cluster prototype captures a representative audio pattern associated with emotional behavior, such as loudness variation, voice instability, reduced pitch, and unvoiced regions. Given an input audio sample, its similarities to the dictionary clusters are converted into class probabilities through the Similarity-to-Probability Dictionary (\oursdsp) module and fused with the AU-guided visual prediction.
Multimodal source pretraining captures generic audiovisual patterns for fine-grained ER, but it does not fully address subject-specific variability of unseen target subjects at inference. 
TTA methods~\cite{sharafi2025disentangled, sharafi2025personalized} have been proposed for personalization of vision encoders and VLMs without access to target labels. 
Recently, CLIP-AUTT~\cite{zeeshan2026clip} performs  AU-prompt adaptation for personalized ER but remains restricted to the visual--textual modality and cannot exploit complementary acoustic cues. 

To address this limitation, we propose \ourstt, a test-time personalization method that assists AU-prompt adaptation with audio-guided window selection and subject-specific modality weighting. Given an unlabeled target video, our method first evaluates consecutive visual windows using the AU-guided visual encoder and computes the visual uncertainty of each window. The complete audio waveform is processed once through the acoustic-cluster dictionary and \oursdsp~module to obtain a clip-level audio prediction, which serves as acoustic guidance for all candidate visual windows. The window with the lowest multimodal selection score is chosen as the most informative region. We then extract the corresponding visual window and its synchronized audio segment, 
Finally, the probabilities from the selected audiovisual region are combined through late fusion. During TTA, only the AU prompts and a lightweight subject-specific fusion parameter are optimized, and both are reset to the source initialization after each target subject.
This preserves the source-subject multimodal prior while allowing the model to adjust the visual--audio balance to the expressive behavior of each unseen target subject.

The main contributions of this paper are as follows:
\noindent \textbf{(1)} \oursft: a multimodal source-pretraining method that combines AU-guided visual--textual representations with a modality-specific acoustic alignment dictionary. The dictionary is constructed from source-domain acoustic clusters and integrated through the \oursdsp~module, enabling efficient audiovisual ER without training a large audio encoder or an additional audio classifier.
\noindent \textbf{(2)} \ourstt: an audiovisual test-time personalization method to adapt to unseen target subjects. It selects an informative synchronized audiovisual region using visual and acoustic guidance, and adapts AU prompts together with a lightweight subject-specific fusion correction initialized from the source-learned modality weight, without requiring target annotations.
\noindent \textbf{(3)} An extensive set of experiments under subject-independent and test-time personalization settings for fine-grained ER. Results on challenging video-based \stressid~and \bah~datasets demonstrate the effectiveness of the proposed \oursft~and \ourstt~methods compared with state-of-the-art emotion-recognition and TTA methods.

\begin{figure*}[t!]
\centering
\includegraphics[width=1.0\linewidth]{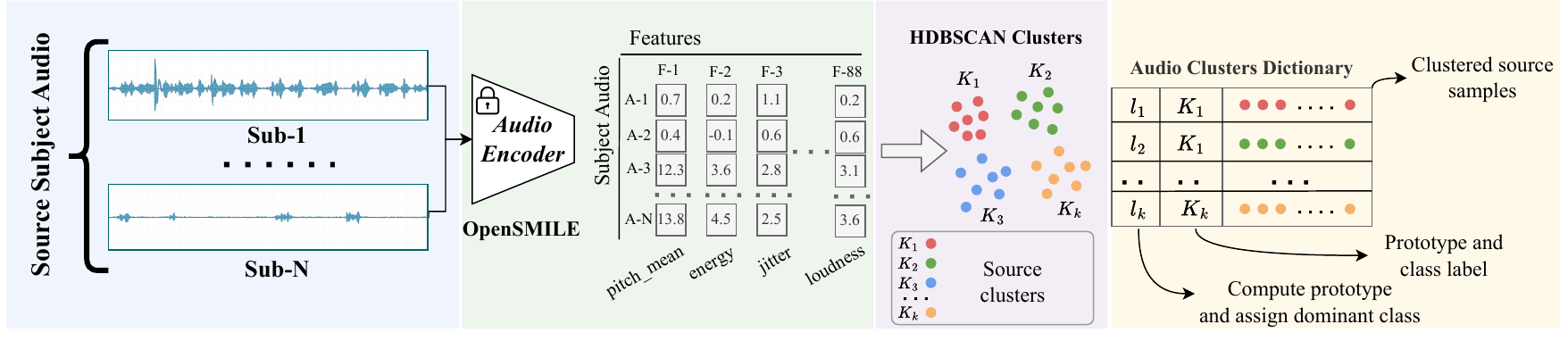}
\vspace{-14pt}
\caption{
\textbf{Modality-Specific Audio Dictionary.}
The pipeline comprises four stages:
\colorbox{blue!4}{input audio from source subjects},
\colorbox{green!5}{OpenSMILE-based acoustic feature extraction},
\colorbox{purple!5}{HDBSCAN-based feature clustering}, and
\colorbox{yellow!10}{audio dictionary construction}.
Each cluster prototype is computed and assigned a class label
based on the dominant class among its samples.
}
\label{fig:mm_audio_dic}      
\vspace{-7pt}
\end{figure*}


\section{Related Work}
\label{sec:relatework}

\noindent\textbf{CLIP-based FER Models.}
\label{sec:clip_fer}
CLIP learns a shared visual--textual embedding space through contrastive pretraining on image--text pairs~\cite{radford2021learning}. For ER, images are matched with emotion-related prompts, and recent methods improve this alignment using prompt engineering, richer textual descriptions, or lightweight adaptation. FineCLIPER combines adapters with fine-grained prompts for dynamic ER~\cite{chen2024finecliper} while EmoCLIP uses sample-specific descriptions for zero-shot video ER~\cite{foteinopoulou2024emoclip}. EmotionCLIP learns from verbal and nonverbal emotional signals~\cite{zhang2023learning}; and Exp-CLIP enhances image--text alignment using LLM-generated descriptions~\cite{zhao2025enhancing}. TTA-CaP introduces cache-based test-time personalization for video FER~\cite{sharafi2026test}. Despite CLIP's strong transferability, these approaches generally rely on source-domain training or task-specific adaptation. 
Recently, CLIP-AUTT~\cite{zeeshan2026clip} introduced a CLIP-based method that learns from diverse source individuals and then applies TTA to adapt to target subjects. However, it is limited to visual--textual modalities, which restricts adaptation when recognition cues are available from other modalities. In this paper, we extend this direction by incorporating audio as an additional modality to guide visual--textual representations and capture more diverse audiovisual patterns for fine-grained ER.

\noindent\textbf{Audio--Guided Multimodal ER.}
Audio provides complementary affective information to visual cues through prosody, voice quality, intensity, and other paralinguistic characteristics. Prior methods~\cite{ortega2019emotion,praveen2022joint,mittal2020m3er} integrate acoustic and visual representations through feature- or decision-level fusion, joint learning, and cross-modal interactions. More recently, audio foundation models have provided general-purpose and affect-aware representations~\cite{koudounas2025voc2vec,ghosh2026audio}, but their computational and memory costs can limit TTA. In contrast, OpenSMILE~\cite{eyben2016geneva} provides fixed and interpretable acoustic descriptors, such as pitch, loudness, shimmer, and voice-quality measures. Rather than treating audio as a generic feature vector and combining it with visual embeddings. In this paper, we use these acoustic descriptors from OpenSmile to construct a modality-specific dictionary. The dictionary is designed to capture recurring vocal patterns that provide structured audio guidance. Similar to how CLIP-AUTT~\cite{zeeshan2026clip} uses AU prompts to guide the visual modality, our acoustic-cluster dictionary guides the audio modality, enabling more informative multimodal learning for fine-grained ER.

\section{Proposed \ours~Methodology} \label{sec:method}

The goal of \ours~is to perform fine-grained ER while enabling efficient test-time personalization. Instead of fusing raw multimodal embeddings through concatenation or generic alignment, we build a modality-specific audio dictionary. During \oursft, the model learns a generic audiovisual representation from diverse source subjects by using dictionary-based audio cues to guide AU-visual predictions. At test time, \ourstt~adapts the model to each target subject by tuning AU prompts with a lightweight subject-specific correction parameter.

\subsection{Modality-Specific Audio Dictionary}
\label{sec:audio_dictionary}

AU prompts serve as fine-grained visual--semantic anchors for representing facial expressions. To complement these visual semantics with acoustic information, we construct a compact modality-specific audio dictionary whose features represent recurring acoustic patterns. The dictionary is created once using the source data and remains fixed during both multimodal source training and test-time personalization, as illustrated in Fig.~\ref{fig:mm_audio_dic}.

\paragraph{Acoustic feature extraction.}
Let \(\mathcal{S}_{a}=\{(a_i,y_i)\}_{i=1}^{N_s}\) denote the source audio set, where \(a_i\) is the waveform associated with the \(i\)-th source video, \(y_i \in \mathcal{Y}\) is its emotion label, and \(N_s\) is the number of source samples. Fixed-dimensional acoustic descriptors are extracted using OpenSMILE~\cite{eyben2016geneva}. In particular, its functional configuration summarizes prosodic, spectral, and voice-quality characteristics into an \(d_a\)-dimensional representation, where \(d_a=88\). The acoustic representation of
\(a_i\) is defined as: $\mathbf{x}_i =
    g_{\mathrm{OS}}(a_i)
    \in \mathbb{R}^{d_a},
    \label{eq:opensmile_extraction}$
where \(g_{\mathrm{OS}}(\cdot)\) denotes the OpenSMILE audio encoder. Extracted representations are stacked to form
\begin{equation}
    \mathbf{X}_{\mathrm{raw}}
    =
    \left[
        \mathbf{x}_1^\top,
        \ldots,
        \mathbf{x}_{N_s}^\top
    \right]^\top
    \in
    \mathbb{R}^{N_s \times d_a}.
    \label{eq:raw_audio_features}
\end{equation}
Since acoustic descriptors have heterogeneous numerical ranges, we standardize each OpenSMILE feature using source-domain statistics before clustering. Let \(\mathbf{z}_i \in \mathbb{R}^{d_a}\) denote the standardized acoustic
representation of the \(i\)-th source audio sample.



\paragraph{Acoustic cluster construction.}
Rather than defining one prototype directly from each expression emotion class, we use HDBSCAN~\cite{mcinnes2017accelerated} to discover \(K\) naturally occurring acoustic clusters from the standardized source representations. Low-density samples identified as noise are excluded from dictionary construction. For each valid cluster \(k\), let \(\mathcal{I}_k\) denote the set of source samples assigned to that cluster. A cluster prototype is obtained by averaging the standardized representations in \(\mathcal{I}_k\), followed by \(\ell_2\)-normalization for cosine-based dictionary matching:
\begin{equation}
    \widetilde{\mathbf{d}}_k
    =
    \frac{1}{|\mathcal{I}_k|}
    \sum_{i\in\mathcal{I}_k}
    \mathbf{z}_i,
    \qquad
    \mathbf{d}_k
    =
    \frac{\widetilde{\mathbf{d}}_k}
    {\left\|\widetilde{\mathbf{d}}_k\right\|_2}.
    \label{eq:audio_cluster_prototype}
\end{equation}
Each normalized prototype summarizes a recurring source-domain acoustic pattern associated with a discovered cluster rather than an individual training sample. Afterwards, each cluster is associated with an emotion class using the majority label among the samples assigned to that cluster:
\begin{equation}
    \ell_k
    =
    \arg\max_{c\in\mathcal{Y}}
    \sum_{i\in\mathcal{I}_k}
    \mathbb{1}[y_i=c],
    \label{eq:audio_atom_label}
\end{equation}
where \(\mathbb{1}[\cdot]\) is the indicator function. This preserves label-independent discovery of acoustic structures while providing the class association required for dictionary-based emotion prediction. The resulting audio dictionary is defined as
\begin{equation}
    \mathcal{D}_{a}
    =
    \left\{
        (\mathbf{d}_k,\ell_k)
    \right\}_{k=1}^{K},
    \qquad
    \mathbf{D}_{a}
    =
    \left[
        \mathbf{d}_1^\top,
        \ldots,
        \mathbf{d}_K^\top
    \right]^\top
    \in
    \mathbb{R}^{K\times d_a}.
    \label{eq:audio_dictionary}
\end{equation}
Together with the AU-based visual-semantic representations, the audio dictionary forms the multimodal representation used in the subsequent
source-training and test-time personalization stages.


\subsection{Multimodal Source Pretraining}
\label{sec:multimodal_pretraining}

\begin{figure}[t!]
\vspace{-10pt}
\centering
\includegraphics[width=\linewidth]{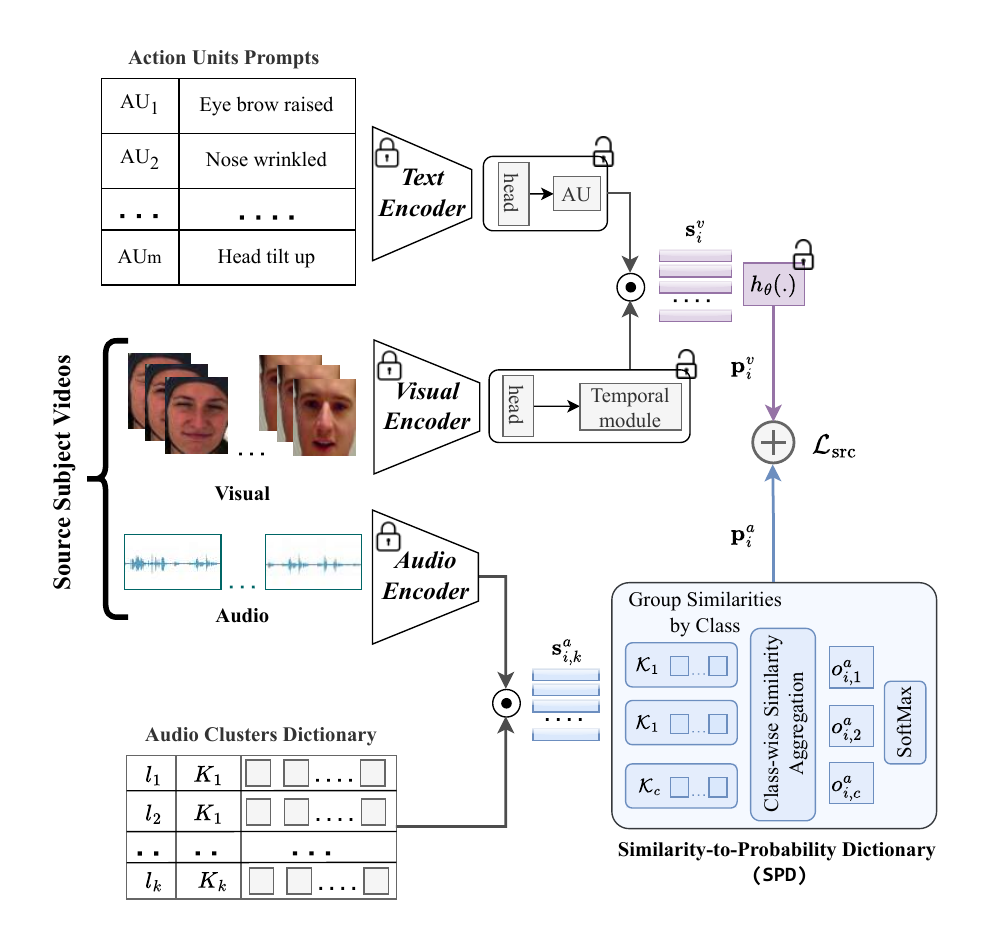}
\vspace{-22pt}
\caption{
\textbf{Overview of \oursft.}
The AU-guided visual model uses frozen CLIP and a learnable temporal classifier for emotion prediction. In parallel, audio features are compared with a fixed acoustic-cluster dictionary and converted into class-level probabilities through an \oursdsp~module. Visual and audio predictions are combined through late fusion and trained with the supervised loss.}
\label{fig:mm_ft}
\vspace{-13pt}
\end{figure}

After constructing the source-domain audio dictionary, we integrate it with the AU-guided visual representation for multimodal source pretraining. As shown in Fig.~\ref{fig:mm_ft}, the proposed model consists of a trainable visual classification head and a fixed dictionary-based audio branch. No separate audio classifier is introduced. Instead, the similarities between an audio sample and the dictionary clusters are converted into class probabilities using the Similarity-to-Probability Dictionary (\oursdsp) module, based on the class association of each cluster. The resulting visual and audio predictions are then combined through late fusion.

Let \(\mathcal{V}_i^s=\{I_{i,f}\}_{f=1}^{F_i}\) denote the \(i\)-th source video with \(F_i\) frames. Following~\cite{zeeshan2026clip}, \oursft~uses frozen CLIP visual and text encoders to compute similarities between video frames and AU prompts. The frame-level visual features are temporally aggregated and compared with AU text embeddings to obtain an AU-similarity representation, which is then mapped by a lightweight visual head to emotion-class probabilities, $\mathbf{p}^{v}_i=h_{\theta}\left(\mathcal{V}_i^s\right),$ where \(\mathbf{p}^{v}_i \in \mathbb{R}^{C}\) denotes the visual prediction over \(C\) emotion classes. The CLIP encoders remain frozen, while the lightweight temporal visual head is optimized on the source domain.

\paragraph{Similarity-to-Probability Dictionary.}
For the synchronized source audio \(a_i\), OpenSMILE features are extracted
and standardized using the source-domain statistics. The resulting representation
\(\mathbf{z}_i\) is \(\ell_2\)-normalized and compared with every cluster in the
fixed audio dictionary, $\mathbf{s}^{a}_i= \mathbf{z}_i\mathbf{D}_{a}^{\top} \in\mathbb{R}^{K}, \label{eq:audio_dictionary_similarity}$ where \(s^{a}_{i,k}\) denotes the cosine similarity between the input audio
representation and the prototype of the \(k\)-th acoustic cluster. Let
\(\ell_k \in \mathcal{Y}\) denote the emotion class associated with cluster
\(k\), and let \(\mathcal{K}_c=\{k\mid \ell_k=c\}\) denote the set of clusters
associated with class \(c\). The \oursdsp~module averages the similarities of all
clusters associated with the same class to obtain the class-level audio score:
\begin{equation}
    o^{a}_{i,c}
    =
    \frac{1}{|\mathcal{K}_c|}
    \sum_{k\in\mathcal{K}_c}
    s^{a}_{i,k}.
    \label{eq:audio_class_score}
\end{equation}
The resulting class scores are converted into audio probabilities as $\mathbf{p}^{a}_i$.
%
%
Since the scores are obtained
directly from the fixed acoustic-cluster dictionary, the audio branch does not
require a trainable audio encoder or classifier.

The visual and audio class probabilities are combined through weighted late fusion, $\mathbf{p}^{av}_i= (1-\alpha_s)\mathbf{p}^{v}_i
+ \alpha_s\mathbf{p}^{a}_i, \label{eq:source_late_fusion}$ where \(\alpha_s\in[0,1]\) controls the contribution of the audio modality and
\(1-\alpha_s\) controls the visual contribution. We parameterize the source fusion weight as, $\alpha_s= \operatorname{sigmoid}(\beta_s),
\label{eq:source_fusion_weight}$ where \(\beta_s\) is a single learnable scalar. This provides a source-derived modality prior that is subsequently used to initialize subject-specific fusion during test-time personalization.

Given source labels \(y_i\), the model is optimized by the negative log-likelihood of the fused prediction:
\begin{equation}
    \mathcal{L}_{\mathrm{src}}
    =
    -\frac{1}{N_s}
    \sum_{i=1}^{N_s}
    \log
    p^{av}_{i,y_i}.
    \label{eq:source_multimodal_loss}
\end{equation}
Only the lightweight visual head and scalar fusion parameter are optimized, while the CLIP encoders, AU text representations, OpenSMILE extractor, and audio dictionary remain fixed.

\subsection{Multimodal Test-Time Personalization}
\label{sec:multimodal_personalization}
\begin{figure}[t!]
\centering
\includegraphics[width=1.05\linewidth]{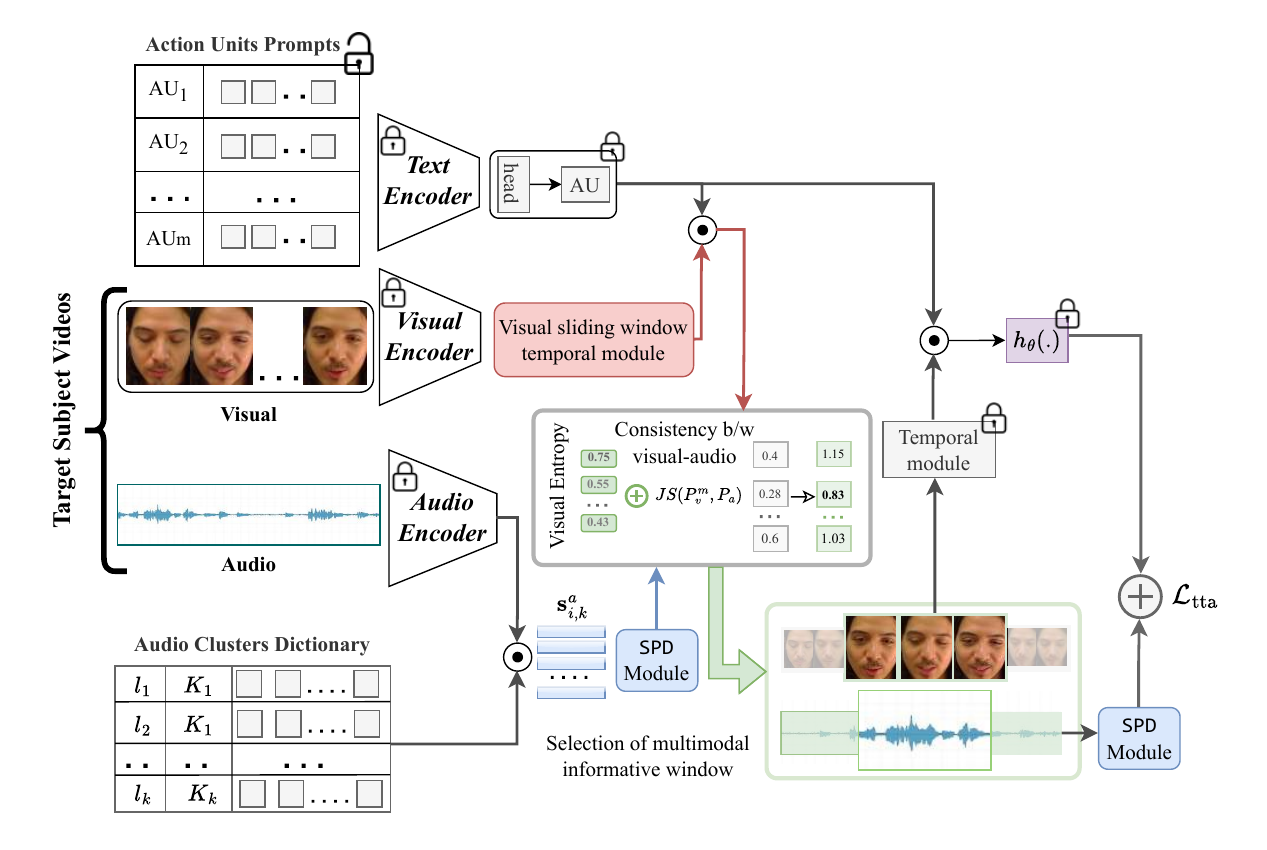}
\vspace{-10pt}
\caption{
\textbf{Overview of \ourstt.}
Visual windows are ranked using visual entropy and audio-guided JS divergence. The lowest-score window and its synchronized audio segment are selected for personalized late fusion, where AU prompts and subject-specific modality weights are adapted while the remaining components are frozen.
}
\label{fig:mm_tt}      
\vspace{-10pt}
\end{figure}

Although multimodal source pretraining learns a generic audiovisual model, facial and vocal expressions can vary considerably across individuals. We therefore introduced a test-time personalization method to jointly adapt the AU prompts and the relative contribution of the visual and audio modalities. As shown in Fig.~\ref{fig:mm_tt} for an unseen target subject, the proposed method first identifies the most informative temporal window using multimodal guidance and extracts the corresponding synchronized visual and audio segments. The selected audiovisual region is then used to adapt the AU prompts and subject-specific fusion weights without requiring target annotations.

\paragraph{Multimodal-guided informative window selection.}

Let \(\mathcal{V}_i^t=\{I_{i,f}\}_{f=0}^{F_i}\) and \(a_i\) denote the visual sequence and synchronized audio waveform of the \(i\)-th target video.  Given a window length \(L\), overlapping visual windows are defined as
\begin{equation}
    \mathcal{W}_{i,m}
    =
    \{I_{i,f}\}_{f=m}^{m+L-1},
    \qquad
    m=0,\ldots,T_i-L.
    \label{eq:target_visual_windows}
\end{equation}
Each candidate window is processed by the AU-guided visual branch to obtain
the class probability \(\mathbf{p}^{v}_{i,m}\). Its informativeness is measured
using normalized prediction entropy:
\begin{equation}
    \mathcal{H}^{v}_{i,m}
    =
    -\frac{1}{\log C}
    \sum_{c=1}^{C}
    p^{v}_{i,m,c}
    \log\!\left(p^{v}_{i,m,c}+\epsilon\right),
    \label{eq:visual_window_entropy}
\end{equation}
where \(C\) denotes the number of emotion classes. The complete audio waveform is processed only once using OpenSMILE, the fixed
acoustic-cluster dictionary, and the \oursdsp~module, producing a clip-level audio
probability
\(
\mathbf{p}^{a}_i=f_a(a_i;\mathcal{D}_a)
\).
This probability is shared across all candidate visual windows. To measure the
agreement between each visual window and the audio prediction, we compute the
normalized Jensen--Shannon divergence:
\begin{equation}
\begin{aligned}
    \mathbf{m}_{i,m}
    &=
    \frac{1}{2}
    \left(
        \mathbf{p}^{v}_{i,m}
        +
        \mathbf{p}^{a}_i
    \right), \\
    \qquad
    \mathcal{D}^{av}_{i,m}
    &=
    \frac{
        \operatorname{KL}
        \left(
            \mathbf{p}^{v}_{i,m}
            \,\|\,\mathbf{m}_{i,m}
        \right)
        +
        \operatorname{KL}
        \left(
            \mathbf{p}^{a}_i
            \,\|\,\mathbf{m}_{i,m}
        \right)
    }{2\log 2}
\end{aligned}
\label{eq:audio_visual_js}
\end{equation}
A low divergence indicates agreement between the visual and audio-acoustic prediction. The final selection score combines the visual score with audiovisual consistency:
\begin{equation}
    \mathcal{S}_{i,m}
    =
    \mathcal{H}^{v}_{i,m}
    +
    \lambda_{\mathrm{a}}
    \mathcal{D}^{av}_{i,m},
    \qquad
    m_i^{*}
    =
    \arg\min_m
    \mathcal{S}_{i,m},
    \label{eq:multimodal_window_selection}
\end{equation}
where \(\lambda_{\mathrm{a}}\) controls the strength of audio guidance. Thus,
the selected window is visually confident while remaining consistent with the
overall acoustic prediction.

\paragraph{Synchronized audiovisual region.}
After selecting the informative visual window, the corresponding audio segment
is extracted from the same temporal interval. Let \(S_i\) denote the number of
samples in the complete waveform. The synchronized audiovisual region is
defined as
\begin{equation}
\begin{aligned}
    s_i^{\mathrm{start}}
    &=
    \left\lfloor
        \frac{m_i^{*}}{T_i}S_i
    \right\rfloor,
    \qquad
    s_i^{\mathrm{end}}
    =
    \left\lfloor
        \frac{m_i^{*}+L}{T_i}S_i
    \right\rfloor, \\
    \mathcal{W}_i^{*}
    &=
    \mathcal{W}_{i,m_i^{*}},
    \qquad
    a_i^{*}
    =
    a_i[
        s_i^{\mathrm{start}}:
        s_i^{\mathrm{end}}
    ].
\end{aligned}
\label{eq:selected_synchronized_region}
\end{equation}
%

The selected visual window \(\mathcal{W}_i^{*}\) and audio segment \(a_i^{*}\) define the same temporal region. For window-selection guidance, however, we use the full-video audio prediction, since short audio chunks may lose broader acoustic context such as pauses, loudness variation, and spectral patterns. A synchronized-local-audio ablation is reported in the appendix.


\paragraph{Subject-specific multimodal adaptation.}
The AU prompts are initialized from the source model and adapted to the target subject. In addition, we personalize the contribution of the audio modality during late fusion. During source pretraining, we learn a scalar fusion parameter \(\beta_s\), which defines the source-domain audio weight as \(\alpha_s=\sigma(\beta_s)\), where \(\sigma(\cdot)\) denotes the sigmoid function. For each target subject \(u\), we introduce a lightweight learnable parameter \(\delta_u\), and compute the subject-specific audio weight as, $\alpha_u=\sigma\left(\operatorname\beta_s+\delta_u\right)$. Thus, the source-learned fusion parameter is retained as a prior, while \(\delta_u\) allows the model to adjust the visual--audio balance for the target subject.

Given the selected visual window and its synchronized audio segment, the visual and audio produce \(\mathbf{p}^{v,*}_i\) and \(\mathbf{p}^{a,*}_i\), respectively. The final  prediction is obtained through subject-specific late fusion:
$\mathbf{p}^{*}_i =(1-\alpha_u)\mathbf{p}^{v,*}_i+\alpha_u\mathbf{p}^{a,*}_i$. Here, \(\alpha_u\) controls the contribution of the audio modality, while \(1-\alpha_u\) controls the contribution of the visual modality. The target model is optimized by minimizing the prediction entropy over the unlabeled videos:
\begin{equation}
    \mathcal{L}_{\mathrm{tta}}
    =
    -
    \frac{1}{N_u}
    \sum_{i=1}^{N_u}
    \sum_{c=1}^{C}
    p^{*}_{i,c}
    \log
    \left(
        p^{*}_{i,c}+\epsilon
    \right),
    \label{eq:multimodal_tta_loss}
\end{equation}
where \(N_u\) is the number of test videos available for the target subject, and only the AU prompts and the subject-specific correction \(\delta_u\) are updated.



\section{Results and Discussion} \label{sec:results}


\begin{table}[t]
\centering
\caption{
Comparison with existing expression recognition (ER) and
test-time adaptation (TTA) methods on \stressid{} and \bah{}.
Results (\%) are averaged over 10 unseen target subjects
per dataset. Methods are evaluated under visual-only
and audiovisual settings.
\emph{ZS}: zero-shot;
\emph{FT}: source-subject fine-tuning;
\emph{TTA}: test-time adaptation.
\textsuperscript{$\dagger$} denotes full CLIP fine-tuning.
}
\vspace{0.3em}
\footnotesize
\setlength{\tabcolsep}{5pt}
\renewcommand{\arraystretch}{0.9}

\begin{tabular}{l l cccc}
\toprule
\multirow{2}{*}{\textbf{Setting}} &
\multirow{2}{*}{\textbf{Method}} &
\multicolumn{2}{c}{\textbf{\stressid}} &
\multicolumn{2}{c}{\textbf{\bah}} \\
\cmidrule(lr){3-4}
\cmidrule(lr){5-6}
& &
\war~$\uparrow$ &
\fonescore~$\uparrow$ &
\war~$\uparrow$ &
\fonescore~$\uparrow$ \\

\midrule

\emph{ZS}
& CLIP-ViT-B/32~\cite{radford2021learning}
{\fontsize{6}{12}}
& 60.4 & 34.8
& 39.5 & 28.1 \\

\midrule

\multirow{10}{*}{\emph{FT}}
& \multicolumn{5}{l}{%
  {\small\bfseries\itshape Visual only}} \\
\addlinespace[2pt]

& CLIP-ViT-B/32\textsuperscript{$\dagger$}
~\cite{radford2021learning}
{\fontsize{6}{12}}
& 67.0 & 44.5
& 60.4 & 39.8 \\

& EmoCLIP~\cite{foteinopoulou2024emoclip}
{\fontsize{6}{12}\selectfont (FG'24)}
& 63.5 & 35.9
& 56.2 & 36.5 \\

& X-CLIP~\cite{ni2022expanding}
{\fontsize{6}{12}\selectfont (ECCV'22)}
& 62.3 & 41.3
& 63.0 & 39.2 \\

& Exp-CLIP~\cite{zhao2025enhancing}
{\fontsize{6}{12}\selectfont (WACV'25)}
& 63.1 & 44.5
& 62.1 & 38.6 \\

& CLIP-AU~\cite{zeeshan2026clip}
{\fontsize{6}{12}\selectfont (ECCV'26)}
& 66.5 & 58.5
& 68.3 & 40.3 \\

\addlinespace[3pt]

& \multicolumn{5}{l}{%
  {\small\bfseries\itshape Visual + Audio}} \\
\addlinespace[2pt]

& Exp-CLIP~\cite{zhao2025enhancing}
{\fontsize{6}{12}\selectfont (WACV'25)}
& 63.5 & 53.2
& 64.3 & 45.7 \\

& CLIP-AU~\cite{zeeshan2026clip}
{\fontsize{6}{12}\selectfont (ECCV'26)}
& 74.4 & 69.0
& 68.6 & 40.0 \\

\rowcolor{gray!15}
& \textbf{\oursft}
& \textbf{76.0} & \textbf{70.4}
& \textbf{70.0} & \textbf{59.4} \\

\midrule

\multirow{15}{*}{\emph{TTA}}
& \multicolumn{5}{l}{%
  {\small\bfseries\itshape Visual only}} \\
\addlinespace[2pt]

& TPT~\cite{shu2022test}
{\fontsize{6}{12}\selectfont (NeurIPS'22)}
& 70.9 & 57.9
& 65.6 & 39.7 \\

& TDA~\cite{karmanov2024efficient}
{\fontsize{6}{12}\selectfont (CVPR'24)}
& 69.7 & 49.9
& 65.2 & 39.9 \\

& DPE~\cite{zhang2024dual}
{\fontsize{6}{12}\selectfont (NeurIPS'24)}
& 71.3 & 54.2
& 66.7 & 39.4 \\

& PromptAlign~\cite{abdul2023align}
{\fontsize{6}{12}\selectfont (NeurIPS'23)}
& 74.6 & 53.2
& 67.1 & 39.7 \\

& ReTA~\cite{liang2025advancing}
{\fontsize{6}{12}\selectfont (ACMMM'25)}
& 71.8 & 52.8
& 67.6 & 39.8 \\

& T3AL~\cite{liberatori2024test}
{\fontsize{6}{12}\selectfont (CVPR'24)}
& 75.9 & 59.4
& 67.9 & 40.7 \\

& MCP~\cite{chen2025multi}
{\fontsize{6}{12}\selectfont (ICCV'25)}
& 75.5 & 58.2
& 67.6 & 40.1 \\

& CRG~\cite{zhai2025mitigating}
{\fontsize{6}{12}\selectfont (ICME'25)}
& 76.5 & 60.3
& 68.1 & 40.8 \\

& CLIP-AUTT~\cite{zeeshan2026clip}
{\fontsize{6}{12}\selectfont (ECCV'26)}
& 80.8 & 77.9
& 69.8 & 41.1 \\

\addlinespace[3pt]

& \multicolumn{5}{l}{%
  {\small\bfseries\itshape Visual + Audio}} \\
\addlinespace[2pt]

& T3AL~\cite{liberatori2024test}
{\fontsize{6}{12}\selectfont (CVPR'24)}
& 77.4 & 61.9
& 65.3 & 45.7 \\

& CRG~\cite{zhai2025mitigating}
{\fontsize{6}{12}\selectfont (ICME'25)}
& 79.5 & 67.1
& 70.0 & 44.3 \\

& CLIP-AUTT~\cite{zeeshan2026clip}
{\fontsize{6}{12}\selectfont (ECCV'26)}
& 80.9 & 78.2
& 70.2 & 42.0 \\

\rowcolor{gray!15}
& \textbf{\ourstt}
& \textbf{81.9} & \textbf{79.4}
& \textbf{72.7} & \textbf{70.2} \\

\bottomrule
\end{tabular}

\label{tab:main_results}
\vspace{-0.5em}
\end{table}

\paragraph{Datasets.}
\ours~is evaluated on two challenging datasets for video-based fine-grained multimodal ER. \stressid~\cite{chaptoukaev2023stressid} contains synchronized audiovisual recordings with 44 subjects as the source and 10 subjects as the target. Behavioural Ambivalence/Hesitancy (\bah)~\cite{gonzalez2025bah} contains 143 subjects as the source domain and retains 10 unseen subjects for TTA. More details on the dataset and target subjects are in the appendix.

\begin{table*}[t]
\centering
\caption{
Subject-wise comparison of \textsc{\ourstt}
with existing TTA methods on six target subjects from
the \stressid~dataset.
Methods are grouped into visual-only and audiovisual
settings. Best results are highlighted in bold.
}
\label{tab:stressid_subjectwise_align_taper}

\begingroup
\fontsize{9}{11}\selectfont
\setlength{\tabcolsep}{5pt}
\renewcommand{\arraystretch}{0.80}


\begin{tabularx}{\textwidth}{
@{}
>{\raggedright\arraybackslash}p{0.20\textwidth}
*{12}{>{\centering\arraybackslash}X}
@{}
}

\toprule

\multirow{3}{*}{\textbf{Method}}
& \multicolumn{6}{c}{\textbf{Men}}
& \multicolumn{6}{c}{\textbf{Women}} \\

\cmidrule(lr){2-7}
\cmidrule(lr){8-13}

& \multicolumn{2}{c}{Sub-1}
& \multicolumn{2}{c}{Sub-2}
& \multicolumn{2}{c}{Sub-3}
& \multicolumn{2}{c}{Sub-4}
& \multicolumn{2}{c}{Sub-5}
& \multicolumn{2}{c}{Sub-6} \\

\cmidrule(lr){2-3}
\cmidrule(lr){4-5}
\cmidrule(lr){6-7}
\cmidrule(lr){8-9}
\cmidrule(lr){10-11}
\cmidrule(lr){12-13}

& \war & \fonescore
& \war & \fonescore
& \war & \fonescore
& \war & \fonescore
& \war & \fonescore
& \war & \fonescore \\

\midrule

\multicolumn{13}{@{}l}{
\textbf{\textit{Visual only}}} \\
\addlinespace[2pt]

TPT~\cite{shu2022test}
& 51.6 & 43.6
& 90.0 & 86.0
& 52.2 & 36.4
& 66.6 & 41.1
& 63.4 & 50.0
& 91.9 & 50.0 \\

TDA~\cite{karmanov2024efficient}
& 45.2 & 40.0
& 75.6 & 50.1
& 49.6 & 35.0
& 41.2 & 29.6
& 75.3 & 45.6
& 91.9 & 50.0 \\

DPE~\cite{zhang2024dual}
& 55.0 & 40.6
& 73.9 & 49.0
& 52.6 & 49.8
& 50.9 & 56.0
& 73.0 & 46.0
& 92.0 & 56.6 \\

PromptAlign~\cite{abdul2023align}
& 61.6 & 45.0
& 78.6 & 45.6
& 51.2 & 48.1
& 60.4 & 44.0
& 81.3 & 58.0
& 90.9 & 45.5 \\

ReTA~\cite{liang2025advancing}
& 50.5 & 41.0
& 82.0 & 53.0
& 46.8 & 36.1
& 49.3 & 39.1
& 80.0 & 53.3
& 93.7 & 59.3 \\

T3AL~\cite{liberatori2024test}
& 62.7 & 48.6
& 80.3 & 48.6
& 54.0 & 51.0
& 68.0 & 61.8
& 77.0 & 68.0
& 93.9 & 66.0 \\

MCP~\cite{chen2025multi}
& 61.0 & 44.5
& 81.5 & 60.0
& 55.0 & 43.6
& 65.0 & 52.2
& 78.0 & 61.2
& 89.7 & 65.0 \\

CRG~\cite{zhai2025mitigating}
& 62.0 & 46.2
& 82.0 & 63.5
& 57.0 & 47.0
& 67.0 & 58.0
& 79.0 & 65.0
& 91.5 & 59.0 \\

CLIP-AUTT~\cite{zeeshan2026clip}
& 63.6 & 63.3
& 90.9 & 90.6
& 54.6 & 47.6
& \textbf{72.7} & 61.1
& 81.8 & 80.3
& \textbf{100.0} & \textbf{100.0} \\

\addlinespace[4pt]

\multicolumn{13}{@{}l}{
\textbf{\textit{Visual + Audio}}} \\
\addlinespace[2pt]

T3AL~\cite{liberatori2024test}
& 64.5 & 54.5
& 83.6 & 38.9
& 63.6 & 60.7
& 69.6 & 60.7
& 81.8 & 80.4
& 92.7 & 61.2 \\

CRG~\cite{zhai2025mitigating}
& 63.6 & 63.6
& 83.6 & 68.9
& 62.7 & 62.6
& 69.7 & 68.6
& 81.8 & 77.1
& 93.6 & 54.2 \\

CLIP-AUTT~\cite{zeeshan2026clip}
& 64.0 & 63.3
& 91.0 & 91.0
& 55.0 & 48.6
& \textbf{72.7} & 61.7
& 81.8 & 80.3
& \textbf{100.0} & \textbf{100.0} \\

\rowcolor{gray!15}
\textbf{\textsc{\ourstt}}
& \textbf{72.7} & \textbf{71.8}
& \textbf{100.0} & \textbf{100.0}
& \textbf{72.7} & \textbf{71.8}
& \textbf{72.7} & \textbf{71.8}
& \textbf{90.9} & \textbf{89.5}
& \textbf{100.0} & \textbf{100.0} \\

\bottomrule
\end{tabularx}

\endgroup
\vspace{-0.8em}
\end{table*}

\textbf{Implementation details.}
The visual module follows the protocol of~\citet{zeeshan2026clip}. For audio, we extract 88-dimensional eGeMAPSv02 descriptors using OpenSMILE~\cite{eyben2016geneva}. During \oursft, video clips are processed with a batch size of \(8\), and all trainable parameters are optimized using AdamW with a learning rate of \(1\times10^{-3}\) and weight decay of \(1\times10^{-4}\). For \ourstt, personalization is performed independently for each target subject, using a batch size of \(1\) to process one video at a time. The model is reset to its source-initialized state after each subject.
For \ourstt, we use an episodic subject-level TTA protocol. Personalization is performed independently for each target subject, which may contain one or multiple videos. Videos are processed sequentially with batch size \(1\), allowing adaptation even when only a single target video is available, and the model is reset to its source-initialized state after each subject. All TTA baselines follow the same data-access protocol, using only unlabeled target videos from the current subject. We report Weighted Average Recall (\war) and \fonescore. Following~\citet{zeeshan2026clip}, we compare with ER methods under fine-tuning and with established baselines under TTA. To ensure a fair comparison, we incorporate audio into existing TTA methods using the same OpenSMILE feature extractor as our approach. The extracted acoustic features are concatenated with the visual representations for audiovisual fusion.


\subsection{Comparison with State-of-the-Art Methods}
\label{sec:sota_results}
\noindent\textbf{Fine-tuning.}

Table~\ref{tab:main_results} compares existing ER and TTA methods under visual-only and audiovisual settings. On \stressid, \oursft~achieves \(76.0\%\) \war~and \(70.4\%\) \fonescore, outperforming visual-only CLIP-AU by \(9.5\) and \(11.9\) percentage points, respectively. Compared with audiovisual CLIP-AU, the improvements are \(1.6 \) and \(1.4\) points, respectively. A more substantial improvement is observed on \bah, where \oursft~achieves \(70.0\%\) \war~and \(59.4\%\) \fonescore, exceeding the strongest audiovisual fine-tuning baselines by \(1.4\) and \(13.7\) points, respectively. Interestingly, simply incorporating audio into CLIP-AU provides only marginal improvements on \bah, with \war~increasing from \(68.3\%\) to \(68.6\%\) while \fonescore~slightly decreases from \(40.3\%\) to \(40.0\%\). In contrast, our substantial gain in \fonescore~highlights the effectiveness of the proposed acoustic-cluster dictionary in capturing fine-grained acoustic patterns that complement AU-guided visual cues, rather than relying on direct audio fusion alone. These improvements are achieved without training a separate audio encoder or an additional audio classifier.

\noindent\textbf{Test-time adaptation.}

Among the TTA methods in Table~\ref{tab:main_results},
\ourstt~achieves the best performance on \stressid,
reaching \(81.9\%\) \war~and \(79.4\%\) \fonescore. Compared with visual-only CLIP-AUTT, this represents improvements of \(1.1\) and \(1.5\) percentage points, respectively, while the gains over audiovisual CLIP-AUTT are \(1.0\) and \(1.2\) points. On the more challenging \bah~dataset, \ourstt~achieves \(72.7\%\) \war~and \(70.2\%\) \fonescore, improving over audiovisual CLIP-AUTT by \(2.5\) and \(28.2\) points, respectively. Notably, simply incorporating audio into existing TTA methods yields limited improvements, with audiovisual CLIP-AUTT achieving only \(42.0\%\) \fonescore~compared with \(41.1\%\) in the visual-only setting. The substantial gain achieved by \ourstt~highlights the importance of effectively leveraging acoustic information rather than relying on direct audio fusion alone. Specifically, the proposed acoustic-cluster dictionary guides informative-window selection and subject-specific modality weighting, complementing AU-prompt adaptation to capture individual variations in facial and acoustic expression patterns and improve recognition of difficult and imbalanced classes.

\noindent\textbf{Personalization.}
Table~\ref{tab:stressid_subjectwise_align_taper} reports the subject-wise results for \stressid~target subjects. \ourstt~achieves the best performance across $6$ subjects, including perfect \war~and \fonescore-scores for \emph{Sub-2} and \emph{Sub-6}. The method also provides substantial improvements for more challenging subjects. For example, on \emph{Sub-3}, \ourstt~improves over CLIP-AUTT from \(54.6\%/47.6\%\) to \(72.7\%/71.8\%\) in \war/\fonescore. On \emph{Sub-4}, both methods obtain \(72.7\%\) \war, while \ourstt~raises the \fonescore~from \(61.1\%\) to \(71.8\%\), indicating more balanced class-level predictions. The consistent subject-wise gains demonstrate the benefit of learning the subject-specific correction parameter while adapting the AU prompts to each target individual. Additional subject-wise results and \bah~dataset results are presented in the appendix.

\begin{figure*}[t!]
\centering

\begin{minipage}[t]{0.60\textwidth}
\vspace{0pt}
\centering
\vspace{0.5mm}
\centerline{(a) Acoustic dictionary interpretability}
\begin{minipage}[t]{0.43\linewidth}
\vspace{0pt}
\centering
\includegraphics[width=\linewidth]{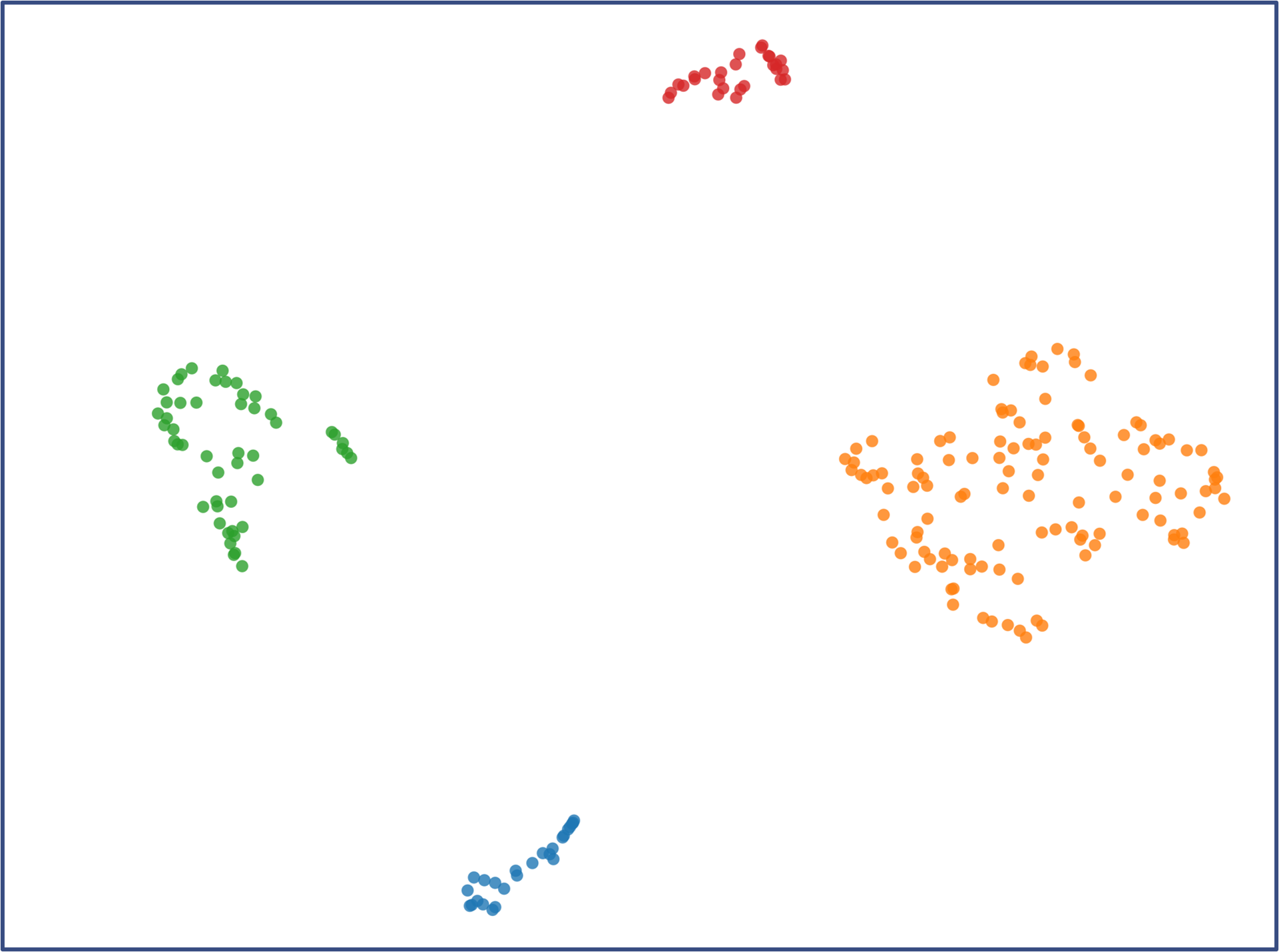}
\end{minipage}
\begin{minipage}[t]{0.53\linewidth}
\vspace{0pt}
\centering

\scriptsize
\setlength{\tabcolsep}{2.5pt}
\renewcommand{\arraystretch}{2.0}

\begin{tabular}{cp{0.68\linewidth}}
\toprule
\textbf{Class} & \textbf{Top Audio Acoustic Cues} \\
\midrule
\rowcolor{cluster1!18}
Stress 
& Spectral energy, loudness variability \\

\rowcolor{cluster2!18}
Stress 
& Spectral slope, loudness level \\

\rowcolor{cluster3!18}
Neutral 
& Spectral balance, pitch level \\

\rowcolor{cluster0!18}
Neutral 
& Unvoiced duration, reduced pitch \\
\bottomrule
\end{tabular}

\end{minipage}

\end{minipage}
\begin{minipage}[t]{0.38\textwidth}
\vspace{0pt}
\centering
\centerline{(b) Audio--visual training ablation}
\includegraphics[width=\linewidth]{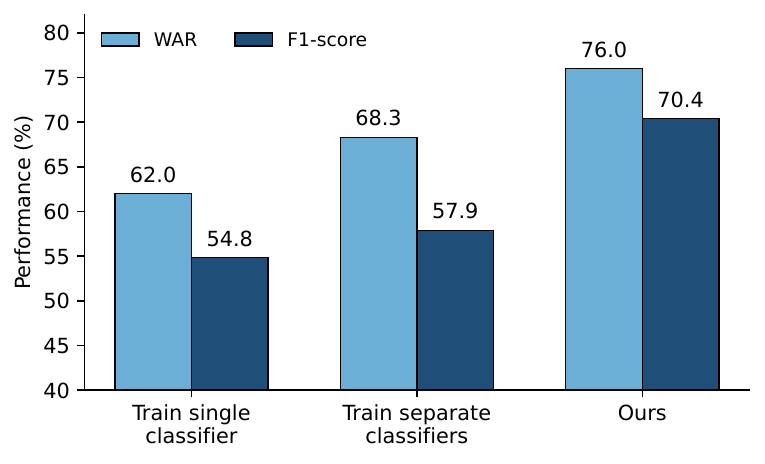}

\end{minipage}
\vspace{-2.5mm}
\caption{
Analysis of the proposed acoustic dictionary and audio--visual training strategy. \textbf{(a)} UMAP visualization of learned OpenSMILE acoustic clusters with their dominant class and main acoustic cues. 
\textbf{(b)} Ablation on audio--visual training strategies under the same training setting.
}
\label{fig:audio_dictionary_and_training_ablation}
\vspace{-4.8mm}
\end{figure*}

\noindent\textbf{Interpretability Analysis of the Acoustic Dictionary.}
We analyze the acoustic clusters learned from \stressid~audio to assess whether the dictionary captures meaningful patterns. As shown in Fig.~\ref{fig:audio_dictionary_and_training_ablation}~(a), the dictionary forms two stress-dominant and two neutral-dominant clusters, capturing diverse acoustic sub-patterns within each class. Since eGeMAPS~\cite{eyben2016geneva} provides interpretable vocal descriptors, the stress clusters are mainly associated with \texttt{spectral energy}, \texttt{loudness variability}, \texttt{spectral slope}, and \texttt{loudness level}, reflecting changes in vocal intensity and spectral structure. In contrast, the neutral clusters are linked to \texttt{spectral balance}, \texttt{pitch level}, \texttt{unvoiced duration}, and \texttt{reduced pitch}, capturing calmer voice and pause-related patterns. This shows that the acoustic dictionary captures diverse class-specific cues, improving robustness to subject-specific vocal patterns.














\subsection{Ablation Studies}

\textbf{Audio--Visual Fusion Techniques.}
To evaluate different strategies for incorporating acoustic
information, we apply three common fusion techniques to the
CLIP-AU~\cite{zeeshan2026clip} backbone: feature concatenation, gated fusion, and
cross-attention~\cite{tzirakis2017end,praveen2022joint,
aslam2024distilling}. As shown in
Table~\ref{tab:ablation_fusion_tta} (Left), these baselines
combine acoustic features with the existing visual-textual
representations of CLIP-AU. Gated fusion and cross-attention
achieve relatively lower performance, potentially due to
the difficulty of learning reliable interactions between
visual and acoustic features. Simple concatenation performs
better, achieving 74.4\% \war~and 69.0\% \fonescore. In comparison,
\oursft~achieves 76.0\% \war~and 70.4\% \fonescore, improving
performance by 1.6 and 1.4 percentage points, respectively.
These results suggest that our proposed acoustic dictionary
provides additional benefits beyond simply concatenating
acoustic features with CLIP-AU representations.

\noindent\textbf{Component Analysis of \ourstt.}
Table~\ref{tab:ablation_fusion_tta}~(Right (a)) analyzes the two main components of~\ourstt. AU prompt tuning alone improves the model by adapting the visual--textual representation to the target subject, reaching \(77.0\%\) \war~and \(72.03\%\) \fonescore. Window selection alone achieves stronger performance, indicating that selecting an informative audiovisual region provides a reliable adaptation signal. Combining AU prompts with window selection gives the most improved results of \(81.9\%\) \war~and \(79.40\%\) \fonescore. These results show that prompt adaptation and informative-window selection are complementary for subject-specific personalization.

\noindent\textbf{Training Strategies for Visual--Audio Learning.} 
We evaluate different visual--audio training strategies. As shown in Fig.~\ref{fig:audio_dictionary_and_training_ablation}~(b), directly concatenating AU--visual and audio--dictionary similarities performs poorly because the higher-dimensional visual vector dominates the classifier. Training separate visual and audio classifiers with late fusion improves performance, but the audio classifier remains weak due to the limited dictionary-similarity input. In contrast, \oursft~keeps the acoustic dictionary fixed and directly maps audio--cluster similarities to class probabilities through \oursdsp, providing more reliable audio guidance.

\begin{table}[t]
\centering
\caption{
\textbf{Left:} Audio--visual fusion strategies applied
to CLIP-AU vs.~\oursft.
\textbf{Right:} (a) Component analysis of \ourstt.
(b) Audio-only comparison.
}
\label{tab:ablation_fusion_tta}

\begingroup
\scriptsize
\setlength{\tabcolsep}{2pt}

\noindent
\raisebox{\dimexpr(\depth-\height)/2\relax}{%
\begin{minipage}{0.49\columnwidth}
\centering
\renewcommand{\arraystretch}{1.65}

\begin{tabular*}{\linewidth}
{@{\extracolsep{\fill}}lcc@{}}
\toprule
\textbf{Fusion} & {\war} & {\fonescore} \\
\midrule
\multicolumn{3}{l}{\textbf{\textit{CLIP-AU}}} \\
Gated fusion    & 60.1 & 51.3 \\
Cross-attention & 64.3 & 51.3 \\
Concatenation   & 74.4 & 69.0 \\
\midrule
\oursft         & 76.0 & 70.4 \\
\bottomrule
\end{tabular*}

\end{minipage}%
}%
\hfill
\raisebox{\dimexpr(\depth-\height)/2\relax}{%
\begin{minipage}{0.49\columnwidth}
\centering
\renewcommand{\arraystretch}{1.05}

\textbf{(a)}\par
\vspace{1mm}

\begin{tabular*}{\linewidth}
{@{\extracolsep{\fill}}cccc@{}}
\toprule
\textbf{AU} & \textbf{Win.} & {\war} & {\fonescore} \\
\midrule
\checkmark &            & 77.0 & 72.0 \\
           & \checkmark & 80.2 & 74.1 \\
\checkmark & \checkmark & 81.9 & 79.4 \\
\bottomrule
\end{tabular*}
\par

\vspace{2mm}

\textbf{(b)}\par
\vspace{1mm}

\begin{tabular*}{\linewidth}
{@{\extracolsep{\fill}}lcc@{}}
\toprule
\textbf{Method} & {\war} & {\fonescore} \\
\midrule
Spectrogram-based & 42.2 & 35.9 \\
EMO-TTA~\cite{shi2026emo} & 47.9 & 42.1 \\
\textbf{Ours} {\tiny(Audio-only)}
 & \textbf{71.5} & \textbf{66.2} \\
\bottomrule
\end{tabular*}
\par

\end{minipage}%
}

\endgroup
\vspace{-3mm}
\end{table}

\noindent\textbf{Effectiveness of the Audio Dictionary.}
To investigate the contribution of our proposed acoustic dictionary,
we compare it against two alternative audio representations on StressID.
First, we consider a spectrogram-based baseline using pretrained CNN14
features to examine whether learned time-frequency representations
capture subtle vocal characteristics such as pitch, loudness, jitter,
and shimmer. Second, we compare with EMO-TTA~\cite{shi2026emo}, which
leverages pretrained CLAP~\cite{elizalde2023clap} audio-text representations and performs
online adaptation by updating class statistics through
expectation-maximization. As shown in Table~\ref{tab:ablation_fusion_tta}~(Right (b)), our acoustic
dictionary achieves higher performance than both alternatives.
Although spectrogram-based embeddings capture rich acoustic information,
they may not explicitly emphasize subtle voice characteristics,
while EMO-TTA relies on global audio-language representations and
class-level statistical adaptation. In contrast, our approach
clusters interpretable OpenSMILE descriptors from source subjects
to construct a dictionary of representative acoustic patterns.
These patterns provide fine-grained acoustic information for better subject-specific emotion recognition.

\section{Conclusion}
\label{sec:conclusion}
We propose \ours, an efficient multimodal test-time personalization approach for video-based ER that combines AU-guided visual semantics with an audio acoustic dictionary. The modality-specific audio dictionary is developed to exploit complementary non-visual cues when facial expressions are subtle or ambiguous, without relying on large trainable audio encoders or generic feature fusion. In \oursft, source-subject audio representations are clustered to construct an acoustic dictionary, where each cluster captures recurring acoustic patterns relevant to emotional states. Additionally, to address subject-specific variability at inference, \ourstt~selects audiovisual regions whose visual predictions are confident and consistent with audio evidence, then adapts AU prompts together with a lightweight subject-specific correction parameter. Experiments on \stressid~and \bah~show that \ours~achieves state-of-the-art results among CLIP-based ER and TTA methods.

\appendix

\section*{Appendix}


\begin{enumerate}
    \item[\textcolor{red}{\textbf{A.}}]
    \textbf{Dataset Details} \dotfill 13
    \begin{enumerate}
        \item[\textcolor{red}{A.1}] \stressid~Dataset \dotfill 13
        \item[\textcolor{red}{A.2}] \bah~Dataset \dotfill 13
        \item[\textcolor{red}{A.3}] Video-preprocessing \dotfill 13
    \end{enumerate}

    \item[\textcolor{red}{\textbf{B.}}]
    \textbf{Implementation Detail} \dotfill 14
    \begin{enumerate}
        \item[\textcolor{red}{B.1}] Algorithm: Modality-Specific Audio Dictionary \dotfill 14
        \item[\textcolor{red}{B.2}] OpenSMILE eGeMAPS Acoustic Parameter Set \dotfill 16
        \item[\textcolor{red}{B.3}] HDBSCAN Hyperparameter Analysis for Audio Dictionary \dotfill 16
    \end{enumerate}

    \item[\textcolor{red}{\textbf{C.}}]
    \textbf{Additional Results on \ourstt} \dotfill 16
    \begin{enumerate}
        \item[\textcolor{red}{C.1}] \stressid~Personalization Results \dotfill 16
        \item[\textcolor{red}{C.2}] \bah~Personalization Results \dotfill 16
        \item[\textcolor{red}{C.3}] Full-Video Audio Guidance vs. Synchronized Audio \dotfill 17
    \end{enumerate}

    \item[\textcolor{red}{\textbf{D.}}]
    \textbf{Additional Ablation Study} \dotfill 18
    \begin{enumerate}
        \item[\textcolor{red}{D.1}] Audiovisual Consistency-Guided Window Selection \dotfill 19
        \item[\textcolor{red}{D.2}] Subject-Specific Adaptive Fusion Weighting \dotfill 19
        \item[\textcolor{red}{D.3}] Effect of Acoustic Dictionary Granularity \dotfill 19
        \item[\textcolor{red}{D.4}] Performance Variability Across Random Seeds \dotfill 20
    \end{enumerate}
\end{enumerate}



\section{Dataset Details}

\subsection{\stressid}~\cite{chaptoukaev2023stressid} is a controlled video-based stress-recognition dataset containing synchronized audio and visual recordings of participants performing 11 tasks designed to elicit subject-specific stress responses. The dataset is suitable for evaluating personalization because stress-related facial and vocal cues can vary substantially across individuals, even under the same task protocol. Following the protocol of~\cite{zeeshan2026clip}, we use 44 subjects for source training and reserve 10 unseen target subjects for test-time personalization: \texttt{kycf}, \texttt{uymz}, \texttt{h8s1}, \texttt{ctzy}, \texttt{p9i3}, \texttt{7h5u}, \texttt{g7r2}, \texttt{b9w0}, \texttt{r3zm}, and \texttt{x1q3}.

\subsection{Behavioural Ambivalence/Hesitancy (\bah)}~\cite{gonzalez2025bah} is a challenging in-the-wild dataset for fine-grained behavioural emotion recognition. It contains audiovisual recordings of participants from diverse demographic backgrounds collected under uncontrolled, real-world conditions, leading to natural variation in facial expressions, vocal patterns, pose, illumination, and recording quality. This makes \bah~particularly suitable for evaluating whether test-time personalization can adapt to unseen subjects under realistic distribution shifts. We use 143 subjects as the source domain and retain 10 unseen subjects for personalization: \texttt{82711}, \texttt{82687}, \texttt{82585}, \texttt{82592}, \texttt{82598}, \texttt{82632}, \texttt{82681}, \texttt{82683}, \texttt{82708}, and \texttt{82714}.

\subsection{Video-preprocessing}

Although the input data are videos, our model processes them as sequences of extracted face frames. For each video, frames are first extracted and faces are cropped before being passed to the visual encoder. In \stressid, the original videos are recorded at $5 fps$, and we sample frames at $1 fps$. During \oursft~(source pre-training), we use a temporal window of $40$ consecutive frames. For \ourstt~(test-time personalization), the multimodal-guided informative window selection module selects windows of size $16$ frames. In \bah, videos are recorded at 24 fps and are typically longer video. Therefore, we use a larger temporal window of 100 consecutive frames. For both datasets, windows are generated with stride 1. During \oursft, we randomly select consecutive frame window from each video/clip. Since each video is associated with a single emotion label, any sampled window inherits the video-level label. This random window sampling acts as temporal augmentation, exposing the model to different portions of the same video and reducing overfitting to a fixed temporal segment. Each frame is resized, center-cropped, converted to a tensor, and normalized using the CLIP image normalization statistics. The same preprocessing is applied to source and target frames, with antialiasing used during target resizing.


\section{Implementation Detail}
All video inputs are processed as sequences of extracted frames rather, where each frame is resized to \(224\times224\), center-cropped, and normalized. For the OpenSMILE audio encoder, all waveforms are resampled to \(16\,\mathrm{kHz}\). During source pre-training, a random consecutive frame window is selected from each video, and the corresponding synchronized audio segment is extracted using the same temporal interval. This ensures that the visual and audio inputs describe the same portion of the video. Since each video is assigned a single emotion label, the selected window inherits the video-level label. Random window sampling also acts as temporal augmentation by exposing the model to different parts of the same video during training. All experiments are run with a fixed seed of $1999$. The same seed is used for Python, NumPy, PyTorch CPU, and CUDA random number generators. We also disable cuDNN benchmarking and enable deterministic cuDNN execution when applicable. All reported results are produced using PyTorch 2.2.0 with CUDA 12.8 on an NVIDIA A100-SXM4-40GB GPU.

\subsection{Algorithm: Modality-Specific Audio Dictionary}
Algorithm~\ref{alg:audio_dictionary} summarizes the construction of the proposed audio dictionary. Given labeled source audio samples, we first extract fixed-dimensional OpenSMILE acoustic features and standardize them using source-domain statistics. HDBSCAN is then applied to the standardized representations to discover valid acoustic clusters, while low-density noise samples are excluded. For each cluster \(k\), the corresponding source-sample index set \(\mathcal{I}_k\) is used to compute a normalized cluster prototype \(\mathbf{d}_k\). The cluster is then assigned a label \(\ell_k\) based on the dominant source class among the samples in \(\mathcal{I}_k\). The final output is the audio dictionary \(\mathcal{D}_{a}\), containing each acoustic prototype and its associated source-derived class label, together with the cluster index sets used for analysis and dictionary-based prediction.

\begin{table*}[t]
\centering
\caption{
Grouped summary of the OpenSMILE eGeMAPS 88-dimensional acoustic parameter set used for the construction of a modality-specific audio dictionary.
}
\label{tab:opensmile_egemaps_features}
\scriptsize
\setlength{\tabcolsep}{4pt}
\renewcommand{\arraystretch}{1.12}
\begin{tabular}{clp{0.72\textwidth}}
\toprule
\textbf{\#} & \textbf{Feature Group} & \textbf{Description} \\
\midrule

\multicolumn{3}{l}{\textbf{A. Minimalistic Low-Level Descriptors (18 LLDs)}} \\
\midrule

1 & Pitch / F0 
& Logarithmic fundamental frequency on a semitone scale, capturing pitch level and pitch variation. \\

2 & Jitter 
& Deviations in consecutive F0 period lengths, reflecting pitch-period irregularity and voice instability. \\

3 & Formant 1--3 frequency 
& Center frequencies of the first, second, and third formants, describing vocal-tract resonance patterns. \\

4 & Formant 1 bandwidth 
& Bandwidth of the first formant, capturing spread around the first vocal-tract resonance. \\

5 & Shimmer 
& Differences in peak amplitudes of consecutive F0 periods, reflecting amplitude instability. \\

6 & Loudness 
& Estimate of perceived signal intensity from the auditory spectrum, capturing vocal energy. \\

7 & Harmonics-to-Noise Ratio 
& Ratio between harmonic and noise-like components, describing voice quality. \\

8 & Alpha ratio 
& Ratio of energy between low-frequency and high-frequency bands, capturing spectral balance. \\

9 & Hammarberg index 
& Ratio between dominant low- and high-frequency spectral peaks, reflecting spectral emphasis. \\

10 & Spectral slope 
& Regression slope of the logarithmic power spectrum in low- and mid-frequency bands. \\

11 & Formant 1--3 relative energy 
& Energy around the first, second, and third formant regions relative to the F0 spectral peak. \\

12 & Harmonic difference H1--H2 
& Energy ratio between the first and second harmonics, related to phonation characteristics. \\

13 & Harmonic difference H1--A3 
& Energy ratio between the first harmonic and the strongest harmonic in the third-formant region. \\

\midrule
\multicolumn{3}{l}{\textbf{B. Functionals Applied to the 18 LLDs}} \\
\midrule

14 & Mean and coefficient of variation 
& Arithmetic mean and coefficient of variation are applied to all 18 LLDs, producing \textbf{36 parameters}. \\

15 & Pitch-specific functionals 
& Additional pitch functionals include percentiles, percentile range, and rising/falling slope statistics, adding \textbf{8 parameters} and increasing the total to \textbf{44 parameters}. \\

16 & Loudness-specific functionals 
& The same additional functionals are applied to loudness, adding \textbf{8 parameters} and increasing the total to \textbf{52 parameters}. \\

17 & Unvoiced spectral descriptors 
& Mean alpha ratio, Hammarberg index, and spectral slopes are computed over unvoiced segments, adding \textbf{4 parameters} and increasing the total to \textbf{56 parameters}. \\

\midrule
\multicolumn{3}{l}{\textbf{C. Temporal Features}} \\
\midrule

18 & Loudness peaks 
& Number of loudness peaks per second, adding \textbf{1 parameter}. \\

19 & Voiced-region duration 
& Mean and standard deviation of continuously voiced regions, adding \textbf{2 parameters}. \\

20 & Unvoiced-region duration 
& Mean and standard deviation of unvoiced regions, approximating pauses, adding \textbf{2 parameters}. \\

21 & Voiced segments per second 
& Number of continuous voiced regions per second, adding \textbf{1 parameter}. Together, temporal features add \textbf{6 parameters}, increasing the total to \textbf{62 parameters}. \\

\midrule
\multicolumn{3}{l}{\textbf{D. Extended eGeMAPS Descriptors}} \\
\midrule

22 & MFCC 1--4 
& Low-order Mel-frequency cepstral coefficients, capturing coarse spectral shape and energy distribution. \\

23 & Spectral flux 
& Difference between spectra of consecutive frames, capturing dynamic spectral changes. \\

24 & Formant 2--3 bandwidth 
& Bandwidths of the second and third formants, completing the formant bandwidth descriptors. \\

25 & Extended functionals 
& Mean and coefficient of variation are applied to the 7 extended LLDs, and additional voiced/unvoiced spectral-flux and MFCC descriptors are included, adding \textbf{25 parameters}. \\

26 & Equivalent sound level 
& Overall sound pressure/intensity level of the audio signal, adding \textbf{1 parameter}. The extended set adds \textbf{26 parameters}, extending the GeMAPSv to \textbf{88 parameters}. \\

\midrule
\multicolumn{3}{l}{\textbf{Total: 88 acoustic parameters}} \\

\bottomrule
\end{tabular}
\end{table*}

\begin{algorithm}[t]
\caption{Audio Dictionary Construction}
\label{alg:audio_dictionary}
\begin{algorithmic}[1]
\Require Labeled source audio set $\mathcal{S}_{a}=\{(a_i,y_i)\}_{i=1}^{N_s}$
\Require OpenSMILE extractor $g_{\mathrm{OS}}(\cdot)$; HDBSCAN
\Ensure Audio dictionary $\mathcal{D}_{a}=\{(\mathbf{d}_k,\ell_k)\}_{k=1}^{K}$ and cluster index sets $\{\mathcal{I}_k\}_{k=1}^{K}$

\State Initialize $\mathbf{X}_{\mathrm{raw}} \gets [\,]$

\For{$i=1$ to $N_s$}
    \State $\mathbf{x}_i \gets g_{\mathrm{OS}}(a_i)$
    \State Append $\mathbf{x}_i$ to $\mathbf{X}_{\mathrm{raw}}$
\EndFor

\State Compute source statistics $\boldsymbol{\mu}_{a}$ and $\boldsymbol{\sigma}_{a}$ from $\mathbf{X}_{\mathrm{raw}}$

\For{$i=1$ to $N_s$}
    \State $\mathbf{z}_i \gets (\mathbf{x}_i-\boldsymbol{\mu}_{a})/(\boldsymbol{\sigma}_{a}+\epsilon)$
\EndFor

\State $\{\mathcal{I}_k\}_{k=1}^{K} \gets \mathrm{HDBSCAN}(\{\mathbf{z}_i\}_{i=1}^{N_s})$
\State Remove low-density noise samples from the discovered clusters
\State Initialize $\mathcal{D}_{a} \gets \emptyset$

\For{$k=1$ to $K$}
    \State Compute cluster prototype:
    $
    \widetilde{\mathbf{d}}_k \gets
    \frac{1}{|\mathcal{I}_k|}
    \sum_{i\in\mathcal{I}_k}\mathbf{z}_i
    $

    \State Normalize prototype:
    $
    \mathbf{d}_k \gets
    \widetilde{\mathbf{d}}_k /
    \|\widetilde{\mathbf{d}}_k\|_2
    $

    \State Assign cluster label from source labels:
    $
    \ell_k \gets
    \arg\max_{q\in\mathcal{Y}}
    \sum_{i\in\mathcal{I}_k}
    \mathbb{1}[y_i=q]
    $

    \State $\mathcal{D}_{a} \gets
    \mathcal{D}_{a}\cup\{(\mathbf{d}_k,\ell_k)\}$
\EndFor

\State \Return $\mathcal{D}_{a}, \{\mathcal{I}_k\}_{k=1}^{K}$
\end{algorithmic}
\end{algorithm}

\begin{figure*}[t!]
\centering
\includegraphics[width=1.0\linewidth]{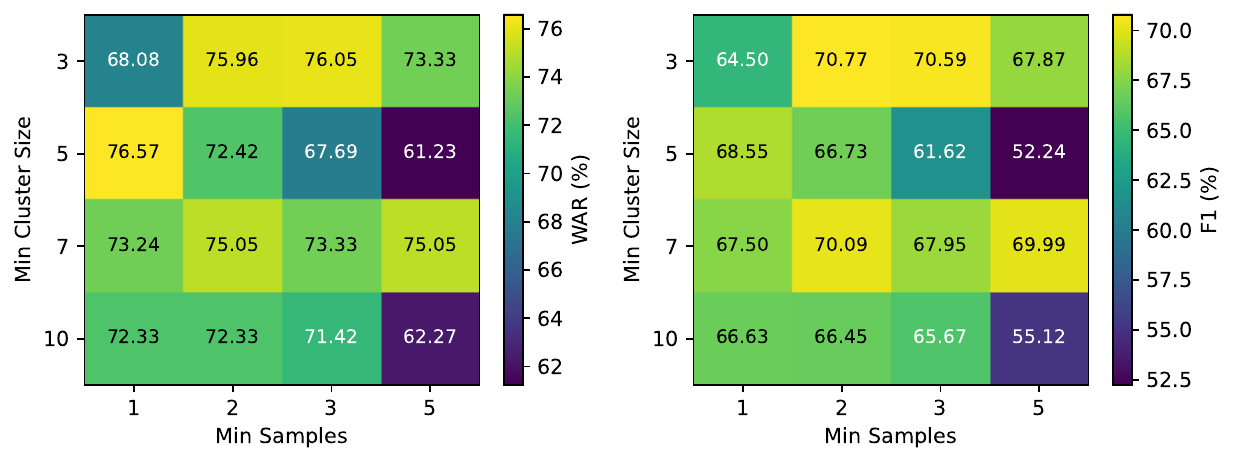}
\caption{
HDBSCAN hyperparameter analysis for audio dictionary construction on \stressid. Each cell reports the average performance over 10 target subjects.
}
\label{fig:hdbscan_analysis}      
\vspace{-10pt}
\end{figure*}

\subsection{OpenSMILE eGeMAPS Acoustic Feature Set}
\label{sec:opensmile_features}


Table~\ref{tab:opensmile_egemaps_features} summarizes the OpenSMILE eGeMAPS~\cite{eyben2016geneva} acoustic parameter set used in our audio dictionary creation. The set starts from 18 low-level descriptors (LLDs) that capture frequency-related, energy/amplitude, and spectral-balance properties of speech, such as pitch, jitter, shimmer, loudness, HNR, formants, spectral slope, and harmonic differences. OpenSMILE then applies statistical functionals to these descriptors, including mean, coefficient of variation, percentiles, percentile range, and rising/falling slope statistics, increasing the representation to 56 parameters. Six temporal parameters describing loudness peaks, voiced regions, unvoiced regions, and voiced-segment rate further increase the minimalistic set to 62 parameters. Finally, the extended eGeMAPS set adds MFCCs, spectral flux, formant bandwidths, additional voiced/unvoiced functionals, and equivalent sound level, resulting in 88 acoustic parameters. These parameters provide interpretable vocal cues that are relevant for emotion-related acoustic patterns. For example, pitch, loudness, jitter, shimmer, spectral balance, and voiced/unvoiced duration can reflect changes in vocal intensity, voice stability, phonation, and pause structure. In the main paper \emph{Sec.4.2}, the \emph{Interpretability Analysis of the Acoustic Dictionary} shows how these OpenSMILE parameters form meaningful acoustic clusters, where each cluster is associated with a dominant emotion class and characterized by its top acoustic cues. This supports the use of the acoustic-cluster dictionary as an interpretable audio representation for fine-grained ER.

\subsection{HDBSCAN Hyperparameter Analysis for Audio Dictionary}
\label{sec:supp_hdbscan_analysis}

To construct the acoustic dictionary, we use HDBSCAN~\cite{mcinnes2017accelerated} rather than standard DBSCAN. Unlike DBSCAN, which relies on a fixed global neighborhood radius, HDBSCAN builds a hierarchy of density-based clusters and can better accommodate clusters with varying densities. This is particularly useful for OpenSMILE acoustic representations, where different vocal patterns may form clusters of varying sizes and densities. HDBSCAN also identifies low-density samples as noise, reducing the influence of potentially unreliable samples on the dictionary prototypes.
We consider two HDBSCAN hyperparameters: \texttt{min\_cluster\_size}, which specifies the minimum cluster size, and \texttt{min\_samples}, which controls the conservativeness of clustering and noise assignment. Importantly, hyperparameter selection is performed exclusively using labeled source-domain data, with the final configuration determined on a held-out source validation set. The selected parameters remain fixed during test-time adaptation to unseen target subjects, and no target labels are used for hyperparameter selection. Figure~\ref{fig:hdbscan_analysis} presents an additional sensitivity analysis, reporting the average \war/\fonescore~across the 10 \stressid~target subjects for different HDBSCAN configurations. These target-domain results are presented only to examine parameter sensitivity and are not used to select the final configuration.
Overall, the heatmaps indicate that moderate HDBSCAN settings provide more reliable acoustic representations. Very small or overly conservative configurations tend to produce less stable performance, while excessively increasing \texttt{min\_samples} often reduces both \war~and \fonescore. This may result from assigning too many samples as noise, thereby reducing dictionary coverage. In contrast, moderate settings preserve diverse acoustic clusters that capture recurring vocal patterns useful for test-time personalization.



\section{Additional Results on \ourstt}
\label{sec:subject_wise_results}

\subsection{\stressid~Personalization Results}
Table~\ref{tab:stressid_subject_war_f1} reports subject-wise personalization results on the 10 \stressid~target subjects, including both visual-only and audiovisual TTA baselines. Overall, \ourstt~achieves the best average
performance, reaching \(81.9\%\) \war~and \(79.4\%\)
\fonescore, outperforming CLIP-AUTT by \(1.1\%\) and
\(1.5\%\), respectively, in the visual-only setting.
Compared with audiovisual CLIP-AUTT, the improvements
are \(1.0\%\) \war~and \(1.2\%\) \fonescore.
Interestingly, simply incorporating audio into existing
TTA methods does not consistently yield substantial
improvements. For instance, audiovisual CLIP-AUTT
improves over its visual-only counterpart by only
\(0.1\%\) \war~and \(0.3\%\) \fonescore.
In contrast, our approach leverages a source-constructed
acoustic dictionary to capture fine-grained acoustic
patterns and guide subject-specific adaptation, rather
than relying on direct audio fusion alone.
The benefits are particularly evident for Sub-2, Sub-3,
Sub-5, Sub-8, and Sub-9, demonstrating the effectiveness
of acoustic-guided personalization.

\subsection{\bah~Personalization Results}

Table~\ref{tab:bah_subject_war_f1} reports subject-wise
personalization results on the more challenging \bah~
dataset, including both visual-only and audiovisual
TTA baselines. Overall, \ourstt~achieves the best
average performance, reaching \(72.7\%\) \war~and
\(70.2\%\) \fonescore, outperforming visual-only
CLIP-AUTT by \(2.9\%\) \war~and \(29.1\%\)
\fonescore. Compared with audiovisual CLIP-AUTT,
the improvements remain substantial, reaching
\(2.5\%\) \war~and \(28.2\%\) \fonescore.
Notably, simply incorporating audio into existing
TTA methods provides relatively limited improvements,
particularly in \fonescore. For instance, audiovisual
CLIP-AUTT improves from \(41.1\%\) to only
\(42.0\%\) \fonescore, whereas \ourstt~achieves
\(70.2\%\). Moreover, our method achieves the
highest \fonescore~on 9 out of 10 target subjects,
demonstrating more balanced predictions across
individuals. These substantial gains highlight
the importance of our source-constructed acoustic
dictionary, which captures recurring fine-grained
acoustic patterns and provides structured guidance
for subject-specific adaptation, rather than
simply incorporating audio features through
conventional fusion.

\subsection{Full-Video Audio Guidance vs. Synchronized Audio}
\label{sec:supp_full_audio_vs_local_audio}

\begin{figure}[t!]
\centering
\includegraphics[width=0.8\linewidth]{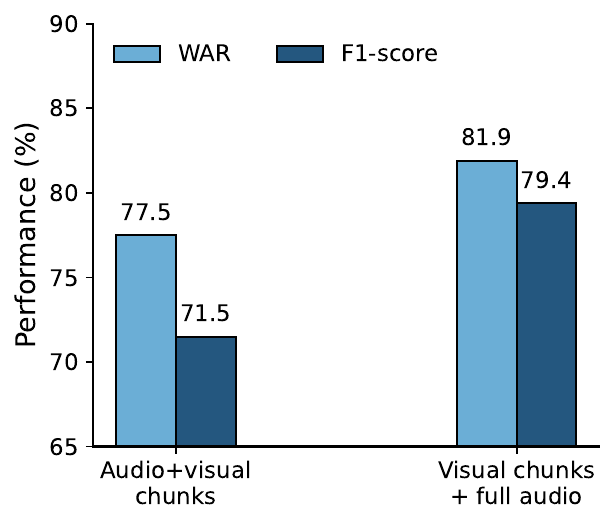}
\vspace{-10pt}
\caption{
Ablation comparing synchronized local audio chunks with complete-video audio guidance for visual-window selection.
}
\label{fig:full_audio_vs_local_audio} 
\end{figure}

We further analyze whether audio should be used as synchronized local chunks or as complete-video context for guiding visual-window selection. As shown in Figure~\ref{fig:full_audio_vs_local_audio}~In the synchronized-audio variant, both the visual input and the audio input are cropped to the same temporal window. This setting achieves \(77.5\%\) \war~and \(71.5\%\) \fonescore. In contrast, using local visual windows with complete-video audio guidance achieves \(81.9\%\) \war~and \(79.4\%\) \fonescore, improving \war~by \(4.4\%\) and \fonescore~by \(7.9\%\).
These results suggest that audio benefits from longer temporal context. Short audio chunks may miss important vocal cues such as pauses, loudness variation, and spectral patterns, while each visual frame still preserves the full facial configuration. Therefore, full-video audio provides more reliable guidance for selecting informative visual windows.

\section{Additional Ablation Study}
\label{sec:additional_ablation}

We conduct additional ablation experiments to further investigate
the contributions of three key components of \ours:
(i) audiovisual consistency-guided informative-window selection,
(ii) subject-specific adaptive fusion, and
(iii) HDBSCAN-based acoustic dictionary construction.
(iv) Performance Variability Across Random Seeds.
All experiments are conducted on the StressID dataset, with
results averaged across 10 target subjects. Unless otherwise
specified, all remaining components and experimental
settings are kept unchanged.

\subsection{Audiovisual Consistency-Guided Window Selection}
\label{sec:ablation_window}

We first examine the contribution of audiovisual consistency
to informative-window selection. Specifically, we compare
window selection based solely on visual prediction entropy
against our proposed strategy, which additionally incorporates
audiovisual Jensen--Shannon (JS) divergence. In both
configurations, subject-adaptive fusion weights are retained
to isolate the effect of window selection. As shown in Table~\ref{tab:ablation_window_fusion},
using visual entropy alone achieves 78.4\% \war~and 72.3\% \fonescore. Incorporating audiovisual consistency
improves performance to 81.9\% \war~and 79.4\% \fonescore.
These improvements suggest that cross-modal agreement
provides complementary information for identifying
informative temporal windows, particularly when visual
expressions are subtle or ambiguous.

\subsection{Subject-Specific Adaptive Fusion Weighting}
\label{sec:ablation_fusion}

We further investigate the contribution of subject-specific
adaptive fusion by comparing it with two fixed-weight
configurations: equal weighting of visual and audio
modalities, and audio-dominant weighting (visual: 0.28,
audio: 0.72). For all three configurations, we use the
same audiovisual JS divergence-based window selection
to isolate th effect of fusion weighting. As reported in Table~\ref{tab:ablation_window_fusion},
equal weighting achieves 65.9\% \war~and 56.3\% \fonescore.
Increasing the audio contribution improves performance
to 77.9\% \war and 73.5\% \fonescore. Our subject-adaptive
fusion achieves the highest performance, with 81.9\%
\war and 79.4\% \fonescore. These findings suggest that
the relative importance of visual and acoustic cues
varies across target subjects, making adaptive fusion
more effective than the evaluated fixed-weight strategies.

\begin{table}[t]
\centering
\caption{Ablation study of informative-window selection
and fusion-weighting strategies on StressID. Results
are averaged across 10 target subjects.}
\vspace{1mm}
\label{tab:ablation_window_fusion}
\small
\setlength{\tabcolsep}{4pt}
\begin{tabular}{@{}llcc@{}}
\toprule
\textbf{Component} & \textbf{Configuration}
& \textbf{\war} & \textbf{\fonescore} \\
\midrule
\multirow{2}{*}{Window selection}
& Visual entropy only & 78.4 & 72.3 \\
& Entropy + AV JS (Ours)
& \textbf{81.9} & \textbf{79.4} \\
\midrule
\multirow{3}{*}{Fusion weighting}
& Fixed equal weights & 65.9 & 56.3 \\
& Fixed audio-dominant & 77.9 & 73.5 \\
& Subject-adaptive (Ours)
& \textbf{81.9} & \textbf{79.4} \\
\bottomrule
\end{tabular}

\vspace{1mm}
\footnotesize
\textit{Note:} Audio-dominant fusion uses fixed
visual and audio weights of 0.28 and 0.72, respectively.
\end{table}

\subsection{Effect of Acoustic Dictionary Granularity}
\label{sec:ablation_audio_clustering}

To further evaluate the contribution of audio clustering,
we compare our HDBSCAN-based acoustic dictionary with
a simpler class-level prototype representation. Instead
of applying HDBSCAN clustering, we construct a single
acoustic prototype for each emotion class by averaging
the corresponding source-domain OpenSMILE feature vectors,
following the same preprocessing and normalization procedure.
All other components and experimental settings remain
unchanged. We evaluate both dictionary configurations
under \oursft~and \ourstt.

\begin{table}[t]
\centering
\caption{Comparison of class-level acoustic prototypes
and the proposed HDBSCAN dictionary on StressID.
Results are averaged across 10 target subjects.}
\vspace{1mm}
\label{tab:ablation_audio_dictionary}
\small
\setlength{\tabcolsep}{5pt}
\renewcommand{\arraystretch}{1.1}
\begin{tabular}{@{}l l c c@{}}
\toprule
\textbf{Method} & \textbf{Audio dictionary} &
\textbf{\war} & \textbf{\fonescore} \\
\midrule
\multirow{3}{*}{\oursft}
& Class-level prototypes & 73.3 & 67.8 \\
& HDBSCAN dictionary (Ours) & \textbf{76.0} & \textbf{70.4} \\
& {\textit{Improvement}} & \textit{+2.7} & \textit{+2.6} \\
\midrule
\multirow{3}{*}{\ourstt}
& Class-level prototypes & 76.2 & 75.0 \\
& HDBSCAN dictionary (Ours) & \textbf{81.9} & \textbf{79.4} \\
& {\textit{Improvement}} & \textit{+5.7} & \textit{+4.4} \\
\bottomrule
\end{tabular}
\end{table}
As shown in Table~\ref{tab:ablation_audio_dictionary},
the HDBSCAN-based dictionary consistently outperforms
class-level prototypes in both settings. For \oursft,
it improves \war and \fonescore by 2.7\% and 2.6\%,
respectively. The improvements are more pronounced for
\ourstt, reaching 5.7\% in \war
and 4.4\% in \fonescore.
These results highlight the importance of capturing
diverse acoustic patterns rather than representing
each emotion class with a single averaged prototype.
Since vocal expressions can vary considerably across
individuals, a single class-level representation may
overlook subtle variations in pitch, loudness, and
other acoustic characteristics. In contrast, the
HDBSCAN-based dictionary retains multiple representative
acoustic patterns from source subjects, providing
richer information for fine-grained emotion recognition
and subsequent subject-specific adaptation.

\subsection{Performance Variability Across Random Seeds}
\label{sec:seed_variability}

To evaluate the robustness of \ours, we conduct
additional experiments using five random seeds
(1999, 2999, 3999, 4999, and 5999) for both source
fine-tuning (\oursft) and test-time adaptation
(\ourstt). All experiments are performed on
StressID, with results averaged across the same 10
target subjects for each seed. We keep the experimental
settings and hyperparameters unchanged across runs.

\begin{table}[t]
\centering
\caption{Performance variability across five random seeds
on StressID. Results are averaged over 10 target subjects.
The last row reports the mean and standard deviation
across seeds.}
\label{tab:seed_variability}
\small
\setlength{\tabcolsep}{5pt}
\renewcommand{\arraystretch}{1.1}
\begin{tabular}{@{}ccccc@{}}
\toprule
& \multicolumn{2}{c}{\textbf{\oursft}}
& \multicolumn{2}{c}{\textbf{\ourstt}} \\
\cmidrule(lr){2-3}
\cmidrule(lr){4-5}
\textbf{Seed} & {\war} & {\fonescore}
& {\war} & {\fonescore} \\
\midrule
1999 & 76.1 & 70.4 & 81.6 & 79.4 \\
2999 & 73.3 & 67.5 & 81.6 & 79.4 \\
3999 & 75.1 & 70.3 & 80.7 & 78.5 \\
4999 & 75.1 & 70.3 & 80.7 & 78.5 \\
5999 & 73.3 & 66.8 & 80.7 & 78.5 \\
\midrule
\textbf{Mean $\pm$ SD}
& 74.6 $\pm$ 1.2
& 69.1 $\pm$ 1.8
& {81.1 $\pm$ 0.5}
& {78.9 $\pm$ 0.5} \\
\bottomrule
\end{tabular}
\end{table}

As shown in Table~\ref{tab:seed_variability},
\ourstt maintains consistent performance
across different random seeds, achieving
81.1 $\pm$ 0.5\% \war and 78.9 $\pm$ 0.5\% \fonescore.
Compared with \oursft, test-time adaptation
improves the average \war by 6.5 percentage points
and \fonescore by 9.8 percentage points.
Furthermore, a two-sided paired t-test across the
five seeds confirms that the improvements from
\oursft~to \ourstt~are statistically
significant for both \war and \fonescore~($p < 0.001$).
These findings demonstrate the consistency of the
proposed test-time adaptation strategy across
different random initializations.


\begin{table*}[t]
\centering
\caption{
Subject-wise personalization performance on 10 \stressid~
target subjects. Methods are grouped into visual-only and
audiovisual settings. Best results in each column are
highlighted in bold.
}
\label{tab:stressid_subject_war_f1}
\setlength{\tabcolsep}{2.2pt}
\renewcommand{\arraystretch}{1.12}


\begin{tabular}{lccccccccccc}
\toprule
\textbf{Method}
& \textbf{Sub-1} & \textbf{Sub-2} & \textbf{Sub-3}
& \textbf{Sub-4} & \textbf{Sub-5} & \textbf{Sub-6}
& \textbf{Sub-7} & \textbf{Sub-8} & \textbf{Sub-9}
& \textbf{Sub-10} & \textbf{Avg} \\
\midrule

\multicolumn{12}{c}{\textbf{\war~(\%)}} \\
\midrule
\multicolumn{12}{l}{\textbf{\textit{Visual only}}} \\

TPT~\cite{shu2022test}
& 74.7 & 51.6 & 90.0 & 88.0 & 52.2
& 77.5 & 66.6 & 63.4 & 54.0 & 91.9 & 70.9 \\

TDA~\cite{karmanov2024efficient}
& 66.9 & 45.2 & 75.6 & 90.1 & 49.6
& 80.0 & 41.2 & 75.3 & 81.8 & 91.9 & 69.7 \\

DPE~\cite{zhang2024dual}
& 64.0 & 55.0 & 73.9 & 90.0 & 52.6
& 80.0 & 50.9 & 73.0 & 81.8 & 92.0 & 71.3 \\

PromptAlign~\cite{abdul2023align}
& 69.9 & 61.6 & 78.6 & 90.9 & 51.2
& 80.0 & 60.4 & 81.3 & 81.8 & 90.9 & 74.6 \\

ReTA~\cite{liang2025advancing}
& 64.5 & 50.5 & 82.0 & 90.0 & 46.8
& 80.0 & 49.3 & 80.0 & 81.8 & 93.7 & 71.8 \\

T3AL~\cite{liberatori2024test}
& 71.3 & 62.7 & 80.3 & 90.2 & 54.0
& 80.0 & 68.0 & 77.0 & 82.0 & 93.9 & 75.9 \\

MCP~\cite{chen2025multi}
& 72.5 & 61.0 & 81.5 & 90.5 & 55.0
& 80.0 & 65.0 & 78.0 & 81.8 & 89.7 & 75.5 \\

CRG~\cite{zhai2025mitigating}
& 74.0 & 62.0 & 82.0 & 90.5 & 57.0
& 80.0 & 67.0 & 79.0 & 82.0 & 91.5 & 76.5 \\

CLIP-AUTT~\cite{zeeshan2026clip}
& \textbf{90.9} & 63.6 & 90.9 & 81.0 & 54.6
& \textbf{100.0} & \textbf{72.7} & 81.8
& 72.7 & \textbf{100.0} & 80.8 \\

\addlinespace[3pt]
\midrule
\multicolumn{12}{l}{\textbf{\textit{Visual + Audio}}} \\

T3AL~\cite{liberatori2024test}
& 72.7 & 64.5 & 83.6 & 81.8 & 63.6
& 80.0 & 69.6 & 81.8 & \textbf{84.5}
& 92.7 & 77.4 \\

CRG~\cite{zhai2025mitigating}
& \textbf{90.9} & 63.6 & 83.6 & \textbf{93.6}
& 62.7 & 80.0 & 69.7 & 81.8 & 75.5
& 93.6 & 79.5 \\

CLIP-AUTT~\cite{zeeshan2026clip}
& \textbf{90.9} & 64.0 & 91.0 & 81.0
& 55.0 & \textbf{100.0} & \textbf{72.7}
& 81.8 & 72.7 & \textbf{100.0} & 80.9 \\

\rowcolor{gray!18}
\textbf{\ourstt}
& 73.1 & \textbf{72.7} & \textbf{100.0}
& 73.6 & \textbf{72.7} & 80.6
& \textbf{72.7} & \textbf{90.9} & 82.3
& \textbf{100.0} & \textbf{81.9} \\

\midrule
\multicolumn{12}{c}{\textbf{\fonescore~(\%)}} \\
\midrule
\multicolumn{12}{l}{\textbf{\textit{Visual only}}} \\

TPT~\cite{shu2022test}
& 70.7 & 43.6 & 86.0 & \textbf{83.1}
& 36.4 & 78.7 & 41.1 & 50.0 & 40.0
& 50.0 & 57.9 \\

TDA~\cite{karmanov2024efficient}
& 45.5 & 40.0 & 50.1 & 81.0 & 35.0
& 80.0 & 29.6 & 45.6 & 42.9 & 50.0 & 49.9 \\

DPE~\cite{zhang2024dual}
& 41.0 & 40.6 & 49.0 & 81.0 & 49.8
& 80.0 & 56.0 & 46.0 & 42.9 & 56.6 & 54.2 \\

PromptAlign~\cite{abdul2023align}
& 41.3 & 45.0 & 45.6 & 82.3 & 48.1
& 80.0 & 44.0 & 58.0 & 42.9 & 45.5 & 53.2 \\

ReTA~\cite{liang2025advancing}
& 43.2 & 41.0 & 53.0 & 80.9 & 36.1
& 80.0 & 39.1 & 53.3 & 42.9 & 59.3 & 52.8 \\

T3AL~\cite{liberatori2024test}
& 46.3 & 48.6 & 48.6 & 80.1 & 51.0
& 80.0 & 61.8 & 68.0 & 44.0 & 66.0 & 59.4 \\

MCP~\cite{chen2025multi}
& 55.0 & 44.5 & 60.0 & 78.3 & 43.6
& 79.1 & 52.2 & 61.2 & 44.0 & 65.0 & 58.2 \\

CRG~\cite{zhai2025mitigating}
& 58.3 & 46.2 & 63.5 & 81.0 & 47.0
& 81.0 & 58.0 & 65.0 & 44.0 & 59.0 & 60.3 \\

CLIP-AUTT~\cite{zeeshan2026clip}
& \textbf{90.6} & 63.3 & 90.6 & 77.0
& 47.6 & \textbf{100.0} & 61.1
& 80.3 & 68.6 & \textbf{100.0} & 77.9 \\

\addlinespace[3pt]
\midrule
\multicolumn{12}{l}{\textbf{\textit{Visual + Audio}}} \\

T3AL~\cite{liberatori2024test}
& 71.8 & 54.5 & 38.9 & 77.1 & 60.7
& 67.0 & 60.7 & 80.4 & 47.6 & 61.2 & 61.9 \\

CRG~\cite{zhai2025mitigating}
& \textbf{90.6} & 63.6 & 68.9 & 60.7
& 62.6 & 80.0 & 68.6 & 77.1
& 45.0 & 54.2 & 67.1 \\

CLIP-AUTT~\cite{zeeshan2026clip}
& \textbf{90.6} & 63.3 & 91.0 & 77.0
& 48.6 & \textbf{100.0} & 61.7
& 80.3 & \textbf{69.7} & \textbf{100.0}
& 78.2 \\

\rowcolor{gray!18}
\textbf{\ourstt}
& 71.8 & \textbf{71.8} & \textbf{100.0}
& 68.6 & \textbf{71.8} & 79.1
& \textbf{71.8} & \textbf{89.5} & 69.4
& \textbf{100.0} & \textbf{79.4} \\

\bottomrule
\end{tabular}%
\end{table*}

\begin{table*}[t]
\centering
\caption{
Subject-wise personalization performance on 10 BAH
target subjects. Methods are grouped into visual-only and
audiovisual settings. Best results in each column are
highlighted in bold.
}
\label{tab:bah_subject_war_f1}
\setlength{\tabcolsep}{3.2pt}
\renewcommand{\arraystretch}{1.12}

\begin{tabular}{lccccccccccc}
\toprule
\textbf{Method}
& \textbf{Sub-1} & \textbf{Sub-2} & \textbf{Sub-3}
& \textbf{Sub-4} & \textbf{Sub-5} & \textbf{Sub-6}
& \textbf{Sub-7} & \textbf{Sub-8} & \textbf{Sub-9}
& \textbf{Sub-10} & \textbf{Avg} \\
\midrule

\multicolumn{12}{c}{\textbf{\war~(\%)}} \\
\midrule
\multicolumn{12}{l}{\textbf{\textit{Visual only}}} \\

TPT~\cite{shu2022test}
& 62.0 & 53.7 & 73.9 & 80.0 & 81.2
& 71.0 & 58.0 & 55.0 & 69.0 & 53.0 & 65.6 \\

TDA~\cite{karmanov2024efficient}
& 58.0 & 53.7 & 75.0 & 80.3 & 79.0
& 71.6 & 58.0 & 55.9 & 69.0 & 51.7 & 65.2 \\

DPE~\cite{zhang2024dual}
& 58.6 & 59.6 & 79.6 & 80.5 & 83.4
& 67.0 & 59.0 & 54.0 & 71.9 & 54.0 & 66.7 \\

PromptAlign~\cite{abdul2023align}
& 59.1 & 59.1 & 72.0 & 84.5 & 84.1
& 72.4 & 58.5 & 55.9 & 71.5 & 54.9 & 67.1 \\

ReTA~\cite{liang2025advancing}
& 61.4 & 60.0 & 72.0 & 84.0 & 84.1
& 72.4 & 58.5 & 55.9 & 72.0 & 56.0 & 67.6 \\

T3AL~\cite{liberatori2024test}
& 61.0 & 58.9 & 75.0 & 85.6 & 83.6
& 74.7 & 60.0 & 56.0 & 71.0 & 53.6 & 67.9 \\

MCP~\cite{chen2025multi}
& 61.0 & 59.5 & 74.0 & 84.5 & 83.5
& 73.0 & 59.0 & 55.5 & 71.5 & 54.5 & 67.6 \\

CRG~\cite{zhai2025mitigating}
& 61.5 & 60.0 & 75.0 & 85.0 & 85.0
& 74.0 & 59.5 & 56.0 & 71.0 & 55.0 & 68.1 \\

CLIP-AUTT~\cite{zeeshan2026clip}
& 54.7 & 61.3 & \textbf{87.2} & \textbf{88.4}
& \textbf{85.9} & \textbf{76.4}
& 61.6 & 56.7 & 72.0 & 54.1 & 69.8 \\

\addlinespace[3pt]
\midrule
\multicolumn{12}{l}{\textbf{\textit{Visual + Audio}}} \\

T3AL~\cite{liberatori2024test}
& 61.4 & 67.1 & 67.1 & 85.4 & 71.4
& 75.1 & \textbf{71.4} & 65.7
& 71.4 & 57.1 & 69.3 \\

CRG~\cite{zhai2025mitigating}
& \textbf{85.7} & 64.3 & 57.1 & 85.4
& 85.4 & 74.1 & 61.4 & 56.9
& \textbf{72.9} & 57.1 & 70.0 \\

CLIP-AUTT~\cite{zeeshan2026clip}
& 52.8 & 67.9 & 80.9 & 86.0 & 84.1
& 72.0 & 65.3 & 55.5 & 72.0
& 65.5 & 70.2 \\

\rowcolor{gray!18}
\textbf{\ourstt}
& 69.8 & \textbf{69.2} & 63.6 & 85.7
& 81.2 & 73.1 & 66.7 & \textbf{69.4}
& 70.6 & \textbf{77.8} & \textbf{72.7} \\

\midrule
\multicolumn{12}{c}{\textbf{\fonescore~(\%)}} \\
\midrule
\multicolumn{12}{l}{\textbf{\textit{Visual only}}} \\

TPT~\cite{shu2022test}
& 40.6 & 35.7 & 43.7 & 45.9 & 45.6
& 43.1 & 35.0 & 34.7 & 40.7 & 32.9 & 39.7 \\

TDA~\cite{karmanov2024efficient}
& 40.0 & 39.7 & 44.4 & 46.0 & 42.0
& 42.6 & 35.0 & 35.5 & 40.7 & 33.2 & 39.9 \\

DPE~\cite{zhang2024dual}
& 34.8 & 37.1 & 44.2 & 46.0 & 45.3
& 43.0 & 37.2 & 32.5 & 41.0 & 33.2 & 39.4 \\

PromptAlign~\cite{abdul2023align}
& 25.0 & 37.0 & 46.9 & 51.0 & 46.1
& 43.5 & 41.0 & 32.5 & 41.0 & 33.2 & 39.7 \\

ReTA~\cite{liang2025advancing}
& 25.0 & 36.9 & 41.9 & 51.0 & 46.1
& 51.2 & 40.0 & 32.5 & 41.0 & 33.2 & 39.8 \\

T3AL~\cite{liberatori2024test}
& 41.6 & 37.1 & 44.7 & 46.0 & 45.2
& 43.0 & 38.0 & 36.2 & 41.0 & 35.0 & 40.7 \\

MCP~\cite{chen2025multi}
& 38.5 & 37.8 & 44.5 & 48.0 & 45.5
& 45.0 & 39.0 & 33.5 & 40.7 & 28.5 & 40.1 \\

CRG~\cite{zhai2025mitigating}
& 40.5 & 38.5 & 44.6 & 48.5 & 45.8
& 46.0 & 40.0 & 34.0 & 40.8 & 29.3 & 40.8 \\

CLIP-AUTT~\cite{zeeshan2026clip}
& 38.8 & 38.0 & 46.6 & 46.9 & 46.2
& 43.3 & 38.1 & 36.2 & 41.9 & 35.1 & 41.1 \\

\addlinespace[3pt]
\midrule
\multicolumn{12}{l}{\textbf{\textit{Visual + Audio}}} \\

T3AL~\cite{liberatori2024test}
& 41.7 & 53.3 & 36.4 & 36.4 & 41.7
& 36.4 & 41.7 & 46.2 & \textbf{70.8}
& 53.3 & 45.7 \\

CRG~\cite{zhai2025mitigating}
& 46.2 & 42.5 & 53.3 & 65.0 & 41.7
& 36.4 & 41.7 & 30.0 & 30.0
& 57.1 & 44.3 \\

CLIP-AUTT~\cite{zeeshan2026clip}
& 32.0 & 36.5 & 45.5 & 46.1 & 45.3
& 41.8 & 39.5 & 35.7 & 41.8
& 55.8 & 42.0 \\

\rowcolor{gray!18}
\textbf{\ourstt}
& \textbf{67.2} & \textbf{60.9} & \textbf{63.6}
& \textbf{81.5} & \textbf{78.2} & \textbf{70.9}
& \textbf{66.3} & \textbf{66.3}
& 70.2 & \textbf{77.5} & \textbf{70.2} \\

\bottomrule
\end{tabular}%
\end{table*}

{
    \small
    \bibliographystyle{ieeenat_fullname}
    \bibliography{main}
}


\end{document}